%% file: main.tex
\documentclass{article}
\let\savedcontentsline\addcontentsline
\usepackage{iclr2027_conference,times}
\iclrfinalcopy
\let\addcontentsline\savedcontentsline
\usepackage{amsfonts}
\usepackage{url}
\usepackage{booktabs}
\usepackage{multirow}
\usepackage{float}
\usepackage{placeins}
\usepackage{needspace}
\usepackage{capt-of}
\usepackage{amsmath}
\usepackage{graphicx}
\usepackage{xcolor}
\usepackage{hyperref}
\usepackage[capitalise]{cleveref}

\hypersetup{hidelinks,breaklinks=true}
\input{authors}
\hypersetup{pdftitle={Invalid Depth Is Not Missing Depth},pdfauthor={\AuthorMetadata},
  pdfsubject={International Conference on Learning Representations (ICLR 2027)},
  pdfkeywords={RGB-D, unseen object instance segmentation, ProxFill, depth sensing},
  bookmarksnumbered=true,bookmarksopen=false,pdfdisplaydoctitle=true}
\newcommand{\best}[1]{\textbf{#1}}
\title{Invalid Depth Is Not Missing Depth}
\author{\AuthorBlock}
\begin{document}
\pdfbookmark[0]{Invalid Depth Is Not Missing Depth}{paper}
\maketitle
\pdfbookmark[1]{Abstract}{summary}
\begin{abstract}
A missing depth measurement is not a measurement of zero. Common RGB-D pipelines for unseen object instance segmentation encode invalid pixels as
$\mathrm{XYZ}=(0,0,0)$, placing them at the optical centre. On OCID and OSD,
$11$--$24\%$ of pixels lack depth, whereas the synthetic training data are
complete. Controlled interventions within frozen checkpoints show that
invalid-depth handling can confound robustness comparisons. In UCN with
validity filtering disabled, removing just $0.5\%$ of valid pixels independently
reduces Object-F to zero. The same fraction of structured removal costs about
one point. We characterize this discrepancy and construct a corruption
protocol that samples the shapes and locations of observed missing regions.
We then test a training-free intervention, \textsc{ProxFill}, which copies the XYZ
triplet of the nearest valid pixel only within a distance threshold. With the
radius fixed on a disjoint development split, it improves Object-F and Boundary-F
by $2.77$ and $6.93$ points on native OSD inputs with UCN+, and by $6.04$ and
$15.11$ points with MSMFormer. Permuting the same vectors among the filled
pixels largely removes the benefit under corruption. Paired controls separate
the effect on predictions from changes to depth-validity filtering. Gains
persist when both corruption-generator components exclude the target collections
and on a real time-of-flight object test across five inference seeds.
These results identify local image--geometry correspondence as a factor in
the measured robustness of the evaluated pipelines.
\end{abstract}

\section{Introduction}

\begin{figure}[H]
\centering
\includegraphics[width=\textwidth]{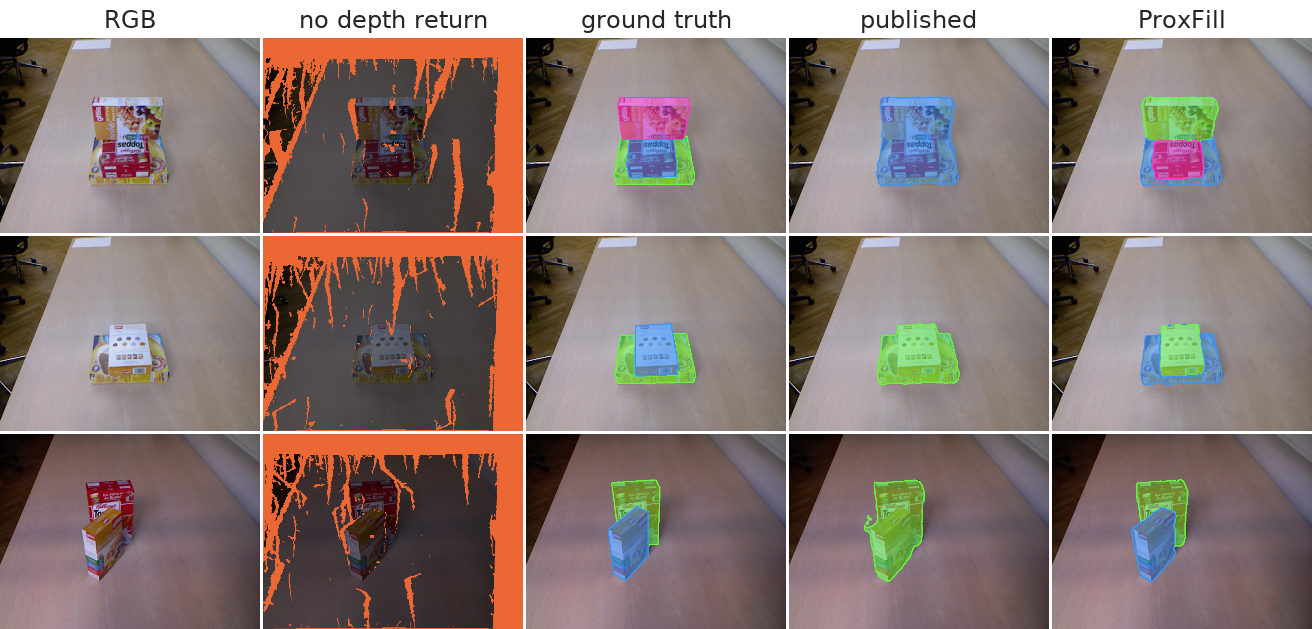}
\caption{Three OSD frames with $10\%$ additional missing depth. The columns show
RGB, missing returns in orange, ground truth, the published pipeline and
\textsc{ProxFill}. In these selected examples, local copying separates objects
that the same checkpoint merges under zero encoding. Object-F changes from
$45.11$ to $95.55$, $50.86$ to $96.26$ and $52.89$ to $95.64$.}
\label{fig:qual}
\end{figure}

Two boxes touch on a table in \cref{fig:qual}. The ground truth separates them.
The published RGB-D pipeline returns a single mask covering both. The same checkpoint
separates them when we change how the input pipeline encodes pixels without a depth
return. The RGB image, the observed 3D points and the network weights are identical.
What did the model see at the missing pixels, and how much of the measured sensitivity
to missing depth comes from this input convention?

Unseen object instance segmentation (UOIS) asks a model to segment every object in a
cluttered scene without knowing the categories, and the dominant recipe trains on synthetic
RGB-D and deploys on real sensors \citep{xie2021uoisnet,xiang2020ucn,lu2023msmformer}. A real sensor may return nothing where the
surface is specular, transparent, out of range, or unmatched across the stereo baseline. In
the organized XYZ tensors consumed by the released UCN and MSMFormer loaders, there is
no explicit validity channel. Both apply \texttt{pcloud[np.isnan(pcloud)] = 0}, turning
NaN returns into finite coordinates at the optical centre. OCID also contains native
zero-depth entries with finite lateral coordinates, which the loaders retain. OCID \citep{suchi2019ocid} is $11.5\%$ invalid and OSD
\citep{richtsfeld2012osd} is $24.3\%$; the synthetic training sets are $0.0\%$.

A region with no depth return therefore becomes a cluster of coincident 3D points
attached to distinct image locations. This affects the geometric features computed
by the predictor. After prediction, a filter rejects masks with too little valid depth. We examine the two stages separately
(\cref{sec:encoding,sec:results}). The project repository is at \mbox{\ProjectLink}.

This paper makes three contributions.

\textbf{A controlled diagnosis.} Reported comparisons show that segmentation systems
differ in their sensitivity to unreliable depth \citep{cao2024uoissam}. Cross-model
comparisons also vary the architecture and training data. We therefore intervene
within fixed pipelines. Disabling depth inpainting in the image-based baseline
has little effect. In UCN, we relocate invalid points along their camera rays and
then test whether the spatial assignment of measured points matters. With a fixed
set of filled pixels and the same multiset of XYZ triplets, local assignment gives
$88.51$ Object-F and a random permutation gives $54.60$ on OSD at $20\%$ requested
removal with filtering disabled (\cref{tab:matched-controls}). This experiment
separates local correspondence from the coverage and marginal distribution of the fill.

\textbf{A test of missing-depth patterns.} Independent removal at $+10\%$ produces about $14{,}600$ components on OSD,
compared with $90$ under structured removal and $49$ in native masks.
We sample connected regions and their locations from observed invalidity masks
(\cref{sec:protocol}). We report the achieved removal at each severity. A
second shape bank and placement prior built exclusively from development frames
separate the effects of the protocol from access to target collections
(\cref{tab:matched-depth}).

\textbf{A training-free intervention.} \textsc{ProxFill} copies one observed XYZ
triplet into an invalid location if the donor falls within a radius selected on
development data. Several local filling rules improve the same frozen predictor
(\cref{tab:control-classical}). We separate the contribution of input handling
from that of post-prediction filtering and measure their computational costs
(\cref{sec:method,sec:results}). On native OSD frames, the effect is larger on
boundaries than on object overlap. On the same checkpoint under additional missingness,
both measures improve even with the original filter retained. A separate imaging-scale
experiment identifies a case where a fixed pixel radius degrades boundary accuracy.

\section{Related work}
\label{sec:related}

\paragraph{RGB-D UOIS.} UOIS-Net \citep{xie2021uoisnet} separates depth-driven mask
proposals from RGB refinement. UCN \citep{xiang2020ucn} instead learns per-pixel RGB-D
embeddings with a metric loss and groups them by mean shift, consuming depth as an
organized point cloud; MSMFormer \citep{lu2023msmformer} builds on UCN's embeddings and
replaces mean shift with transformer layers, so it inherits the same input convention.
UOAIS \citep{back2022uoais} adds amodal reasoning. All are trained on synthetic data and
evaluated on OCID and OSD.

\paragraph{Responses to unreliable depth.} FTEA \citep{zhang2023ftea} adapts the BatchNorm affine parameters of a
simulation-trained UCN at test time, with the convolutional weights frozen.
UOIS-SAM \citep{cao2024uoissam} segments from RGB using a
promptable foundation model \citep{kirillov2023sam} and reports that RGB-D methods drop
sharply on datasets rich in transparent and reflective objects
\citep{wang2022phocal,jung2024housecat6d}, attributing this to ``sensitivity to noisy depth
data''. Our complementary question concerns invalid-input handling within a fixed predictor.

\paragraph{Filling invalid depth.} A large literature already fills the pixels a depth sensor
does not return, including for the exact surfaces that cause the failure: \citet{sajjan2020cleargrasp}
detect transparent surfaces, \emph{remove} their depth and reconstruct it by optimisation, and
\citet{fang2022transcg} contribute $58$K real frames for transparent-object completion.
Other work studies single-image depth completion \citep{zhang2018deepcompletion},
sparse-to-dense prediction \citep{ma2018sparsetodense} and spatial propagation
\citep{park2020nlspn}. \citet{liu2025specular} condition a diffusion model on RGB-D
and semantic labels to estimate visible and occluded specular surfaces. Our downstream
test asks whether lower reconstruction error improves instance segmentation for a fixed
predictor. A trained front-end achieves $35\%$ lower masked depth error than nearest
copying but gives lower segmentation scores (\cref{app:learned}). We report matched
classical alternatives in \cref{app:control-new}.

\paragraph{Corruption protocols and sensor noise.}
\citet{hendrycks2019corruptions} study severity-graded image corruptions. We use
independent pixel removal as a diagnostic and measure how its geometry differs from
observed sensor holes (\cref{sec:protocol}). Empirical sensor models characterize
depth error \citep{nguyen2012kinectnoise}. DREDS simulates active stereo for specular
and transparent objects and supports learned restoration \citep{dai2022dreds}.
PRISM models sensing invalidation separately from errors in measured depth
\citep{liang2026prism}. Our generator resamples observed shapes and locations.
Whether this also reproduces the distribution of missing returns on specific materials
is an empirical question. We test it with transparent and opaque pairs in \cref{app:matched-depth}.

\paragraph{Post-hoc mask correction.} Boundary refiners such as BPR \citep{tang2021bpr}
improve mask quality after the fact. We show in \cref{app:learned} that post-hoc editing
of the \emph{instance set} --- dropping or merging masks --- has under one point of headroom
on a strong backbone, so the gains reported here do not come from that channel.

\section{Input encoding as a robustness confound}
\label{sec:encoding}

Two tested pipelines behave differently under degradation, and the difference is large
enough to be read as an architectural result. This section tests input encoding as a
confound in that comparison through interventions within a fixed checkpoint; architecture
and training also differ across pipelines.

\paragraph{What the two encodings do with an invalid pixel.} In an organized point cloud the
three channels are metric coordinates, so writing $\mathrm{XYZ}=(0,0,0)$ places the pixel at
the camera centre. A NaN region converted this way becomes coincident 3D points at the origin,
assigned to different image locations in the organized tensor. This changes the local
image--geometry correspondence. An image encoding writes the same pixel as an intensity,
where an invalid pixel does not directly specify a 3D coordinate. The gap in the tested
pipelines is large enough to be mistaken for an architectural one: under our i.i.d.\ diagnostic,
UCN without its validity filter emits zero instances once a further $0.5\%$ of pixels lose
their return, while the image-encoded model remains stable. That particular number is a
result of a protocol that poorly matches observed sensor failures (\cref{sec:protocol}); under
the structured one the collapse becomes a $14$--$16$ point decline rather than a cliff.
Such comparisons need to control input handling before attributing the gap to architecture.

\paragraph{Testing the origin, the values and locality.} The argument so
far contrasts two codebases, which leaves architecture as a confound. We therefore test the
mechanism inside a single network with no training and no weight change, by moving the invalid
points elsewhere along their \emph{own} camera rays --- intrinsics recovered per frame by
least squares from the valid points (reprojection error rounded to $0.0$\,px). The
invalid pixel set is identical in every variant; only the 3D position assigned to it differs.
The depth-validity post-filter is disabled throughout, because it keys on $z\le0$ and would
otherwise be active for the published encoding and inert for every relocated one
(\cref{app:sentinel}).

Two things follow. The published convention is the worst in-range choice on clean input:
moving these points to \emph{any} depth inside the frame's own valid range, even an obviously
wrong one, recovers $4.4$ Object-F, so $\mathrm{XYZ}=(0,0,0)$ is not a neutral way to spell
``no data''. But relocating them is not the repair either. The \textsc{shuffled} row permutes
the depth values \textsc{ProxFill} would have written across the invalid pixels: the multiset
of depths is exactly right and only the assignment of value to pixel is wrong, and it loses
$24.6$ Object-F under degradation. This supports the value of spatial correspondence in the evaluated input. A separate
control holds both the filled-pixel set and complete XYZ multiset fixed: local versus
shuffled assignment gives $88.51$ versus $54.60$ Object-F under corruption
(\cref{app:matched-controls}).

\paragraph{Separating encoding and inpainting.} DA-Fusion \citep{park2026dafusion} encodes depth as a
normalized single-channel image, where an invalid pixel becomes an intensity extreme rather
than a 3D outlier, and additionally Telea-inpaints \citep{telea2004inpainting} its depth
before inference. We test the contribution of inpainting by disabling it inside DA-Fusion
with all else held fixed (\cref{tab:inpaint}). Removing it changes clean Object-F by $+0.21$
on OSD and costs at most $1.03$ points at the highest severity. Inpainting has a small effect
in this comparison; DA-Fusion itself declines from $88.82$ to $80.45$ under structured removal.
The within-model test separates this preprocessing effect, while architecture and training
remain part of cross-model rankings.

\begin{table}[t]
\centering
\caption{Inpainting control. DA-Fusion with its depth inpainting switched off,
everything else fixed, under the calibrated corruption of \cref{sec:protocol}. Object-F.}
\label{tab:inpaint}
\small
\begin{tabular}{lcccc}
\toprule
& \multicolumn{2}{c}{OSD-111} & \multicolumn{2}{c}{OCID-200} \\
\cmidrule(lr){2-3}\cmidrule(lr){4-5}
Severity & inpaint on & inpaint off & inpaint on & inpaint off \\
\midrule
clean & 88.82 & 89.03 & 85.25 & 85.16 \\
$+5\%$ & 88.96 & 88.71 & 85.41 & 85.14 \\
$+10\%$ & 88.00 & 87.78 & 85.25 & 84.95 \\
$+20\%$ & 80.45 & 79.42 & 85.15 & 84.51 \\
\bottomrule
\end{tabular}
\end{table}

\section{Structured corruption from observed missing-depth patterns}
\label{sec:protocol}

\begin{figure}[t]
\centering
\includegraphics[width=\textwidth]{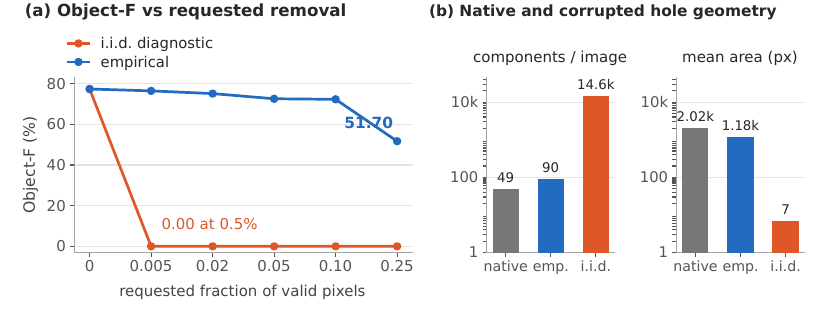}
\caption{Independent pixel removal differs from observed missing-depth patterns. \textbf{(a)} UCN on OSD with the
post-filter off: i.i.d.\ pixel removal produces a cliff --- zero instances at $0.5\%$ added
missing depth --- while structured removal degrades smoothly. \textbf{(b)} At a
matched total missing fraction the two models differ by two to three orders of magnitude in
both the number of invalid regions and their size; the empirical generator stays within an
order of magnitude of the native sensor statistics.}
\label{fig:dose}

\vspace{0pt}
\begin{minipage}[t]{0.51\textwidth}
\centering
\captionof{table}{OSD native holes and two $+10\%$ removal patterns.}
\label{tab:holes}
\small
\begin{tabular}{@{}l@{\hspace{5pt}}c@{\hspace{5pt}}c@{\hspace{5pt}}c@{}}
\toprule
Model & missing & holes/img & mean px \\
\midrule
native sensor & 24.3\% & 49 & 2{,}017 \\
structured (ours) & 32.0\% & \best{90} & \best{1{,}176} \\
i.i.d.\ diagnostic & 31.8\% & 14{,}582 & 7 \\
\bottomrule
\end{tabular}
\end{minipage}\hfill
\begin{minipage}[t]{0.45\textwidth}
\centering
\captionof{table}{Dose response, UCN on OSD, post-filter off. Object-F.}
\label{tab:dose}
\small
\begin{tabular}{lcc}
\toprule
Added missing & i.i.d. & structured \\
\midrule
0 & 77.37 & 77.37 \\
0.005 & \best{0.00} & 76.44 \\
0.02 & 0.00 & 75.11 \\
0.05 & 0.00 & 72.57 \\
0.10 & 0.00 & 72.29 \\
0.25 & 0.00 & 51.70 \\
\bottomrule
\end{tabular}
\end{minipage}
\end{figure}

We first diagnose robustness by removing pixels i.i.d.\ at a target rate. This does not
match the observed sensors. We measured the invalid regions of both benchmarks directly:
OSD has $49$ connected invalid components per frame with a mean area of $2{,}017$\,px
(median $4$, heavy-tailed), concentrated at the frame border by $2.82\times$; OCID has $10$
components of mean area $3{,}642$\,px, border-concentrated by $7.10\times$. Removing
i.i.d.\ pixels at a requested $+10\%$ produces ${\approx}14{,}600$ components of
mean area $7$\,px --- two to three orders of magnitude off in both statistics
(\cref{tab:holes}).

The spatial pattern matters even at low severity (\cref{tab:dose}). With the
post-filter disabled, UCN emits zero instances after $0.5\%$ independent removal.
At the same rate, structured removal costs about one Object-F point, with the score
decreasing to $51.70$ at $25\%$. OSD already has roughly $24\%$ native invalidity.
The fraction of missing pixels alone therefore cannot explain the failure.
Robustness comparisons should specify both the spatial pattern of removal and the
pipeline's handling of invalid points.

\paragraph{Sampling observed holes.} We extract connected components from native
invalid masks and sample their locations from the empirical spatial distribution of
invalid pixels. We omit components larger than a quarter of the image, which often
represent the field of view. A sampled component may overlap pixels that were
already invalid. For that reason we measure the fraction of \emph{initially valid}
pixels actually removed, in addition to the requested rate (\cref{app:protocol-detail}).

The original protocol is transductive. Although the bank excludes the current
frame from its shape draws, unlabeled evaluation frames contribute to the bank and
placement prior. A second experiment builds both statistics from the $120$ ARID10
development frames alone. Continuing each sequence of whole-hole placements until
it reaches the requested severity yields a mean of $20.02\%$ on both targets
(\cref{tab:matched-depth}).

At similar added severity, the structured generator produces $90$ components of
mean area $1{,}176$ pixels, compared with $14{,}582$ of area $7$ for independent
removal (\cref{tab:holes}). Matching the distribution of connected regions does
not specify which surfaces fail. We examine that distinction with paired transparent
and painted objects in \cref{app:matched-depth}.

\section{ProxFill for local XYZ copying}
\label{sec:method}

\begin{figure}[t]
\centering
\includegraphics[width=\textwidth]{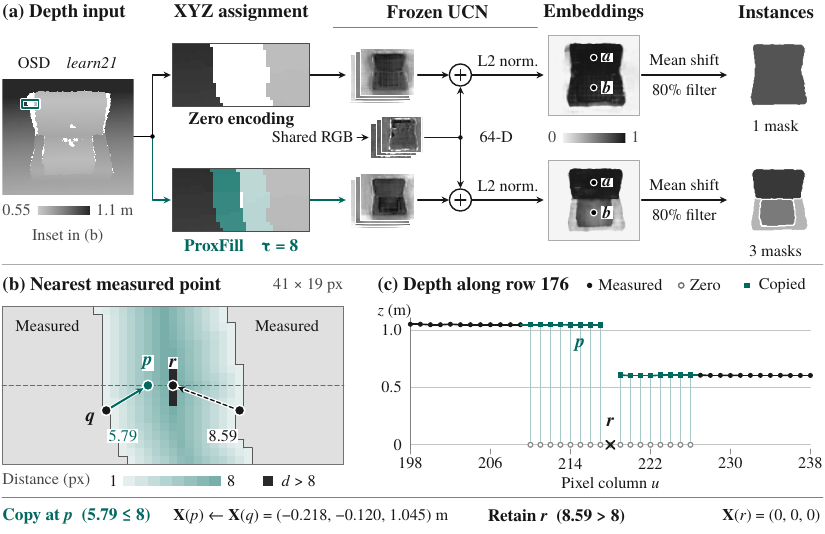}
\caption{\textbf{Local XYZ assignment in frozen UCN.}
\textbf{(a)} Both passes use the same RGB image, weights and clustering seed.
The two windows show the $z$ component of XYZ. White marks zero entries and
teal marks local copies. UCN adds the two feature streams and clusters normalized
64-dimensional embeddings. We visualize their cosine similarity to pixel $a$,
with $b$ on a second object. Each pass retains masks with at least $80\%$ positive
depth in its input. \textbf{(b)} The full-frame distance transform gives an accepted
donor $q$ for $p$ and a rejected donor for $r$ (dashed). \textbf{(c)} On row 176
of OSD \emph{learn21}, the two sides retain distinct depths and the centre stays zero.}
\label{fig:method}
\end{figure}

\cref{fig:method} illustrates the local assumption behind \textsc{ProxFill}.
A depth profile crosses a hole between two surfaces. The closest measured points
on opposite sides have different depths. Copying from the nearer side retains the
observed depth step over much of the hole. A point sufficiently far from both sides
keeps its original input. The donor search is two-dimensional, so a pixel on the
displayed row can take its coordinates from a different row.

This operation acts on recorded observations after acquisition and before segmentation.
Sensor-specific confidence screening or depth correction can precede it. The donor can
lie on the wrong surface at an occlusion boundary, and large holes may have no nearby
support. Unconditional filling helps on OSD, where holes are small and often lie on
objects, and hurts on OCID at high severity, where holes are larger and concentrate
near the image border (\cref{tab:robust}). These differences motivate an explicit
limit on the distance to measured geometry.

Consider the two missing pixels $p=(215,176)$ and $r=(218,176)$ in \cref{fig:method}. They are separated
by just three columns. The measured point $q=(210,179)$ lies three rows below $p$, at an
estimated distance of $5.79$ pixels. Copying all three coordinates keeps the donor
on its original camera ray. At $r$ the closest return is $8.59$ pixels away, so the
gate leaves the input unchanged. All lookups use the original measurements. A value
inserted at $p$ cannot become a new donor for $r$.

\Needspace{17\baselineskip}
\begin{samepage}
Let $\mathcal V=\{(u,v):p_z(u,v)>0\}$ be the measured pixels. If $\mathcal V=\emptyset$,
the input is unchanged; otherwise the nearest valid neighbour and its image-space distance
define the gate:
\begingroup
\large
\begin{gather}
\mathcal N(u,v)\in\operatorname*{arg\,min}_{\mathbf q\in\mathcal V}
\|(u,v)-\mathbf q\|_2,\qquad
d(u,v)=\|(u,v)-\mathcal N(u,v)\|_2.
\label{eq:nearest-valid}
\\[3pt]
\hat{\mathbf{p}}(u,v) =
\begin{cases}
\mathbf{p}(u,v) & \text{if } (u,v) \text{ has a return},\\
\mathbf{p}\big(\mathcal{N}(u,v)\big) & \text{if } d(u,v) \le \tau,\\
\mathbf{p}(u,v) & \text{otherwise},
\end{cases}
\label{eq:proxfill}
\end{gather}
\endgroup
\end{samepage}
Measured returns and entries outside the gate are unchanged, including native invalid
loader values. The implementation uses a
labelled L2 approximation (\cref{app:encoding-detail}); $\tau=0$ recovers the published
behaviour and $\tau=\infty$ unconditional filling. We call this \textsc{ProxFill}:
proximity-gated filling of invalid depths.

\paragraph{Protocol for $\tau$.} We select $\tau=8$ on $120$ OCID ARID10 frames by
maximising mean clean and $+20\%$ Object-F over six candidates
(\cref{eq:tau-selection,tab:tau-selection}). ARID20, YCB10 and all of OSD are held
out, making OSD a cross-dataset test. Nothing is trained and no parameters are added.

\paragraph{Sensitivity to the radius.} To test how strongly performance depends on
the selected value, we swept $\tau$ over fifteen radii
as a later diagnostic (\cref{app:tausweep}). This uses $200$ ARID10 frames, separately from
the original six-candidate selection on $120$ frames. Across this sweep, every $\tau$ from $4$ to $12$ lands within $0.5$ of the best mean clean/corrupted Object-F.
The value chosen originally, $\tau{=}8$, trails $10$ by $0.097$ points and is retained;
OSD clean/corrupted maxima occur at $16/6$. No fixed extreme serves both datasets:
unconditional filling loses on ARID10 at $+20\%$ ($76.54$ versus $83.94$ for no filling),
whereas no filling loses on OSD ($70.29$ versus $87.09$).

\paragraph{Local support and stability.} Under a pinhole model, nominal physical reach scales
as $z\tau/f$. For a donor $X(q)=g(q)+e(q)$ on the same $L$-Lipschitz surface as the target,
$\|X(q)-g(p)\|_2\leq\|e(q)\|_2+Ld(p,q)$ in the pixel or calibrated-angle metric.
With support and donor assignment fixed, copying cannot amplify the maximum pointwise
perturbation; filled values never become new donors. \cref{app:conditional} gives both
conditional derivations and the target-ray comparison.

\section{Experiments}
\label{sec:results}

\paragraph{Setup.} We use the official public checkpoints of UCN \citep{xiang2020ucn} and
MSMFormer \citep{lu2023msmformer} without modification, and the standard UOIS evaluator
(Hungarian matching maximizes total overlap F; Boundary P/R/F uses the same assignment).
F@75 is the per-frame fraction of ground-truth objects recovered at overlap F $>0.75$;
dataset metrics average frames equally. \texttt{UCN+} and \texttt{MSMFormer+} denote the
published two-stage variants with crop refinement. Degradation uses the empirical generator
of \cref{sec:protocol}.

\paragraph{A noise floor, measured rather than assumed.} UCN samples mean-shift seeds from
the torch RNG, so we reset that stream before every inference. This is necessary but not
sufficient, because the clustering contains CUDA reductions that are not run-to-run
reproducible: re-running the same comparison on the same frames with the same seed, per-frame
Object-F still moves on a quarter to a half of frames, by up to $21$ points on one frame. The
\emph{paired} quantity is stable. Over five repetitions the OSD-111 gain has standard
deviation $0.17$ clean (mean $+2.89$) and $0.64$ at $+20\%$ (mean $+17.79$); over three on
$400$ held-out OCID frames, $0.035$ clean (mean $+0.17$) and $0.094$ at $+20\%$ (mean
$+3.66$). Even the smallest effect we report, the OCID clean gain, is several times its own
deviation and never changed sign. This measures inference variability; scene sampling is assessed separately below.

\paragraph{Clean accuracy.} \cref{tab:osd} reports OSD-111 with every method run through one
evaluator. The lower block is the claim: the same scalar, with $\tau$ fixed once on a disjoint
split and never retuned, improves four published checkpoints --- two UCN stages and two
MSMFormer stages, two different architectures --- on all five metrics, by $+2.51$ to $+6.04$
Object-F and $+6.93$ to $+15.11$ Boundary-F. Nothing is trained and no parameter is added;
these comparisons retain the original validity filter. Against the unmodified reference
points, corrected UCN takes the best recall ($91.26$), and corrected UCN+ the best F@75
($87.81$), the fraction of objects recovered at Overlap-F $>0.75$.
One row leads Object-F: a DA-Fusion variant we trained ourselves reaches $90.26$ against
$90.05$, using $462$M parameters and $30{,}000$ iterations of training. It also leads
Boundary-F, in a different training/resource setting. The matched checkpoints establish
the benefit of the input intervention without changing the predictor.

\begin{table}[t]
\centering
\caption{OSD-111, clean input. Every row is our own run under one shared evaluator, so the
columns are comparable to each other; they are not comparable to numbers reported in the
original papers, which is the point of \cref{sec:protocol}. \emph{Cost} is what the row spends
beyond a released checkpoint. The lower block is the result: one unchanged scalar improves
four published checkpoints spanning two architectures, on every metric, while adding no
parameters and training on nothing --- so each $\Delta$ is attributable to the input encoding
within each matched checkpoint. The highest clean Object-F in the table belongs to a $462$M-parameter Swin-L model we
trained for $30{,}000$ iterations, which it wins by $0.21$.}
\label{tab:osd}
\footnotesize
\setlength{\tabcolsep}{3.4pt}
\begin{tabular}{@{}l l l ccccc@{}}
\toprule
Method & depth encoding & cost & Obj-P & Obj-R & Obj-F & Bnd-F & F@75 \\
\midrule
\multicolumn{8}{@{}l}{\emph{Reference points, reproduced but not modified here}} \\
ZISVFM \citep{zhang2025zisvfm} & RGB $+$ VFM & zero-shot & 78.22 & 74.55 & 75.07 & 51.18 & 67.21 \\
UncOS \citep{fang2024uncos} & RGB $+$ VFM & zero-shot & 87.61 & 85.85 & 86.48 & 81.01 & 80.16 \\
UCN+ $+$ BPR & point cloud & COCO refiner & 87.40 & 88.28 & 87.80 & 78.84 & 80.25 \\
DA-Fusion & depth image & 462M, 10k it. & 89.79 & 87.98 & 88.82 & 80.15 & 83.02 \\
DA-Fusion & depth image & 462M, 30k it. & \best{90.77} & 89.87 & \best{90.26} & \best{83.99} & 86.28 \\
\midrule
\multicolumn{8}{@{}l}{\emph{Point-cloud pipelines: released checkpoint, then the same checkpoint corrected}} \\
MSMFormer & point cloud & --- & 79.54 & 86.45 & 82.81 & 60.61 & 79.41 \\
\quad \best{\textsc{ProxFill}} & point cloud & $+0$ params & 87.96 & 89.83 & 88.85 & 75.72 & 84.31 \\
\quad \emph{$\Delta$} & & & \emph{$+8.42$} & \emph{$+3.38$} & \emph{$+6.04$} & \emph{$+15.11$} & \emph{$+4.90$} \\
\addlinespace[1.5pt]
UCN & point cloud & --- & 84.27 & 88.42 & 86.26 & 67.38 & 79.78 \\
\quad \best{\textsc{ProxFill}} & point cloud & $+0$ params & 86.93 & \best{91.26} & 89.03 & 74.44 & 85.47 \\
\quad \emph{$\Delta$} & & & \emph{$+2.66$} & \emph{$+2.84$} & \emph{$+2.77$} & \emph{$+7.06$} & \emph{$+5.69$} \\
\addlinespace[1.5pt]
MSMFormer+ & point cloud & --- & 87.07 & 86.28 & 86.50 & 68.30 & 80.55 \\
\quad \best{\textsc{ProxFill}} & point cloud & $+0$ params & 88.85 & 89.25 & 89.01 & 76.21 & 86.20 \\
\quad \emph{$\Delta$} & & & \emph{$+1.78$} & \emph{$+2.97$} & \emph{$+2.51$} & \emph{$+7.91$} & \emph{$+5.65$} \\
\addlinespace[1.5pt]
UCN+ & point cloud & --- & 87.18 & 87.43 & 87.28 & 70.50 & 82.45 \\
\quad \best{\textsc{ProxFill}} & point cloud & $+0$ params & 89.39 & 90.75 & 90.05 & 77.43 & \best{87.81} \\
\quad \emph{$\Delta$} & & & \emph{$+2.21$} & \emph{$+3.32$} & \emph{$+2.77$} & \emph{$+6.93$} & \emph{$+5.36$} \\
\bottomrule
\end{tabular}
\end{table}

\paragraph{Robustness.} \cref{tab:robust} sweeps both datasets under the structured protocol,
each dataset from a single run so that its twelve cells are exactly paired. On OSD the
published pipeline falls from $86.19$ to $69.98$ Object-F at $+20\%$ severity while
\textsc{ProxFill} goes from $89.17$ to $88.85$ --- a macro gain of $10.6$ Object-F and
$17.7$ Boundary-F. On OCID the published pipeline degrades more gently, from $89.32$ to
$86.49$, and \textsc{ProxFill} does not degrade at all: $89.64$ clean, $89.66$ at $+20\%$,
which is above the published pipeline's \emph{clean} accuracy. The unconditional-fill column
is what makes the argument: on OSD it captures most but not all of the gain, and on OCID at
$+20\%$ it drops to $85.32$, \emph{below} the $86.49$ of leaving the holes alone. Filling is
not what helps; filling only where a real measurement is close is.

\begin{table}[t]
\centering
\caption{UCN robustness under the structured protocol. Scores are Object-F\,/\,Boundary-F
(\%) on all $111$ OSD frames and the $1{,}570$ held-out OCID frames from ARID20 and
YCB10. The macro row averages the three nonzero removal levels. Unconditional filling
on OCID at $+20\%$ gives $85.32$ Object-F, below the original input at $86.49$.}
\label{tab:robust}
\small
\setlength{\tabcolsep}{4pt}
\begin{tabular}{@{}l ccc c ccc@{}}
\toprule
& \multicolumn{3}{c}{OSD-111} & & \multicolumn{3}{c}{OCID held out} \\
\cmidrule(lr){2-4}\cmidrule(lr){6-8}
Severity & published & uncond.\ fill & \textsc{ProxFill} & & published & uncond.\ fill & \textsc{ProxFill} \\
\midrule
clean   & 86.19\,/\,67.41 & 88.66\,/\,73.64 & \best{89.17\,/\,74.62} & & 89.32\,/\,78.81 & 89.04\,/\,79.75 & \best{89.64\,/\,79.64} \\
$+5\%$  & 84.34\,/\,63.71 & 88.29\,/\,73.03 & \best{89.19\,/\,74.58} & & 88.69\,/\,76.52 & 88.46\,/\,78.70 & \best{89.63\,/\,79.55} \\
$+10\%$ & 80.80\,/\,58.27 & 87.88\,/\,71.46 & \best{88.95\,/\,74.05} & & 88.18\,/\,74.78 & 87.64\,/\,77.37 & \best{89.62\,/\,79.39} \\
$+20\%$ & 69.98\,/\,47.15 & 86.88\,/\,69.02 & \best{88.85\,/\,73.68} & & 86.49\,/\,70.17 & 85.32\,/\,73.83 & \best{89.66\,/\,79.04} \\
\midrule
macro   & 78.37\,/\,56.38 & 87.68\,/\,71.17 & \best{89.00\,/\,74.10} & & 87.79\,/\,73.82 & 87.14\,/\,76.63 & \best{89.64\,/\,79.33} \\
\bottomrule
\end{tabular}
\end{table}

\begin{figure}[t]
\centering
\includegraphics[width=\textwidth]{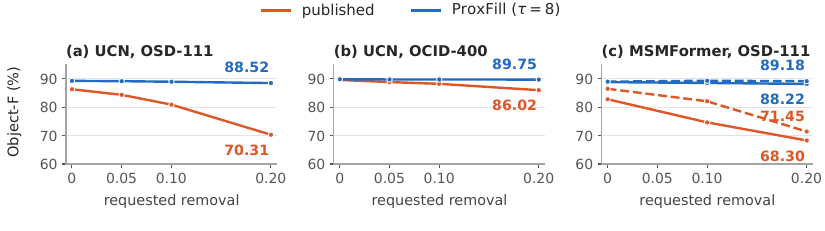}
\caption{Object-F across requested removal levels. Panels (a) and (b) show separate
UCN sweeps on OSD-111 and $400$ uniformly sampled held-out OCID frames.
The latter uses a smaller sample than \cref{tab:robust}. With \textsc{ProxFill},
OCID Object-F changes from $89.85$ to $89.75$. Dashed curves in (c) show
MSMFormer+ with crop refinement. At $20\%$ requested removal its corrected score
of $89.18$ exceeds the original pipeline's clean score of $86.50$.}
\label{fig:sweep}
\end{figure}

\paragraph{Significance and repeatability.} OCID bundles ARID10, ARID20 and YCB10, and $\tau$
was fitted on ARID10 alone. \cref{app:sig} crosses the held-out collections with all three
metrics under the archived paired image-level bootstrap. Under degradation every interval
on every split excludes zero. Whole-cluster resampling additionally merges paired views
into $50$ directory clusters and uses $20{,}000$ paired draws: corrupted OCID1570 gains are
$+3.174$ Object-F [$2.527,3.872$] and $+8.876$ Boundary-F [$7.797,10.064$].
Clean Object-F is $+0.317$ [$0.009,0.653$] with frame weights and $+0.266$
[$-0.036,0.603$] with equal cluster weights. These descriptive intervals assess scene
dependence separately from inference variability. \cref{app:control-new} reports the
complete collection comparisons and independent-source OCID200 analysis.

\paragraph{Transfer.} \cref{app:msm} applies the same $\tau$ to MSMFormer with nothing
retuned. The published model loses $14.51$ Object-F between clean and $+20\%$ severity and
the published two-stage variant loses $15.05$; with \textsc{ProxFill} both are flat to within $0.8$,
and the \textsc{ProxFill} two-stage model at $+20\%$ ($89.18$) is above the published one on undegraded
input ($86.50$). \textsc{ProxFill} also beats unconditional filling at every severity and on both
stages, which is the pattern \cref{tab:robust} showed on a different backbone and dataset.

\paragraph{Cost.} \textsc{ProxFill} is a distance transform and a gather: $6.94$\,ms on CPU
in the archived A800 stage measurements. The depth-validity post-filter costs $28.52$\,ms;
adding filling and removing this filter changes the measured stage sum from $84.73$ to
$63.15$\,ms ($25.5\%$), excluding I/O and crop refinement (\cref{app:cost}). Accuracy gains
also hold with the filter retained. A separate four-pipeline measurement gives a combined-minus-
baseline difference of $-0.232$\,ms [$-1.738,1.044$] (\cref{tab:control-timing}).
These are implementation-specific costs, distinct from accuracy attribution.

\paragraph{When the flaw matters.} The fraction of invalid depth \emph{inside ground-truth
objects} helps interpret the clean gains: $0.028$ on OSD and $0.000$ on OCID, where OSD
gains three points and OCID a third of one. \cref{tab:strat} stratifies $261$ held-out frames
by that quantity. Recomputing tied ranks gives Spearman $+0.333$, with Pearson $+0.048$;
this weak association does not predict gain magnitude. Region-conditioned missingness
and cross-sensor controls provide additional diagnostics in \cref{app:control-new}.

\paragraph{Learned alternatives.} We evaluate three learned alternatives on splits
disjoint from their fitting data. None improves over its respective reference method.
We test
a per-instance gate over $21$ descriptors ($74.45$ macro Object-F against $75.45$ for doing
nothing), a $108$K-parameter depth-completion front-end, and a classifier trained directly on
the measured change in Object-F when a hole's fill decision is flipped ($0.730$ under
frame-grouped cross-validation against $0.766$ for the scalar). \cref{app:learned} gives each
in full. The depth-completion result is the informative one: it reaches $35\%$ lower masked
depth $L_1$ than nearest-valid fill and \emph{still} loses downstream on the held-out splits at
every tested confidence threshold. In this comparison, lower reconstruction error does
not yield higher segmentation scores; the downstream objective matters. A greedy per-hole oracle improves over the fixed gate by $0.53$ to $5.81$ points (\cref{app:learned}).

\subsection{Controlled attribution and sensor transfer}
\label{sec:added-controls}
\label{sec:controls}
\label{sec:sensor-transfer}

\paragraph{Filling and filtering.} \cref{tab:control-factorial} evaluates all $111$
OSD frames with frozen UCN and three inference seeds. Filtering on/off reuses the
same raw predictions. Filling improves accuracy in both settings. Under a fixed
pre-fill support reference, changing predictions still gives $+2.915$ clean and
$+5.747$ corrupted Object-F; the other contrasts quantify support and its interaction
with predictions. Requested $20\%$ removal achieves $20.13\%$.

\paragraph{Classical local controls.} With the same checkpoint, fill targets and
retained filter, target-ray propagation, gated Telea and RGB-guided filling give
$88.68$, $88.95$ and $88.98$ corrupted Object-F, alongside $88.57$ for ProxFill and
$70.96$ for zero input. Their shared gains support local input handling as the common
factor, with ProxFill a simple reference intervention (\cref{tab:control-classical}).

\input{controls/attribution_combined}

\paragraph{Independent corruption sources and support.} Building both bank and spatial
prior only from the original $120$ ARID10 development frames yields gains on both targets. Filling raises
Object-F / Boundary-F from $89.31/76.23$ to $90.68/80.28$ on OCID200 and from $84.64/65.05$
to $89.03/73.82$ on OSD. At a $20\%$ request, achieved removal is $13.91\%$ and $9.70\%$,
respectively. \cref{app:control-new} reports seed counts, whole-cluster intervals and
regional diagnostics, including zero native versus $2.2125\%$ added object missingness
on the $188$ object-containing OCID frames; all $200$ frames remain in evaluation.

Extending the same placement sequences brings mean removal to $20.02\%$ on both
targets. With the filter retained, Object-F rises from $82.29$ to $88.76$ on OSD
and from $88.16$ to $90.55$ on OCID200 in a single paired run (\cref{tab:matched-depth}).

\paragraph{Cumulative missingness.} Nested dilation of native OSD holes removes $2.24\%$,
$4.49\%$ and $8.93\%$ of initially valid points across all $111$ frames. At the strongest
mask plus uniform $\pm1\%$ donor-depth noise, the original gate and checkpoint give
$88.69/74.22$ Object-F / Boundary-F versus $75.67/54.86$ for zero input. Gains also hold
without filtering (\cref{app:cumulative}). These perturbations do not simulate the physics of sunlight, rain or multipath.

\paragraph{Real ToF.} All $52$ preselected HomebrewedDB Kinect-v2 frames from $13$ scenes
\citep{kaskman2019homebrewed} remain in the object-task comparison. In the original seed,
Object-F / Boundary-F increases from $62.75/43.27$ to $65.86/44.66$. With the original gate,
checkpoint and filter, gains across five inference seeds are $+3.00$--$3.70$ Object-F and
$+1.39$--$2.56$ Boundary-F. \cref{app:tof,tab:tof} gives both filter settings, a gate fixed
from calibration before scoring, and every scene, including illumination/appearance variations.

\paragraph{Imaging scale and donor geometry.} On the fixed $100$-frame HouseCat6D pilot,
native Object-F / Boundary-F improves from $41.72/21.03$ to $54.72/21.40$ with frozen UCN
and the retained filter. Both native/VGA scaling anchors and all five scenes are in
\cref{app:control-new}. \cref{app:conditional} compares XYZ copying with target-ray
propagation, connecting local input utility to the recorded geometry.

\paragraph{Outdoor local support.} The preselected first $50$ complete OS2-128 bridge scans
use calibrated beam directions and an eight-step angular gate. At $40\%$ removal, local
copying reduces mean discrepancy over all withheld recorded targets from $10.067$ to
$0.955$\,m; permuting the identical donor multiset gives $16.115$--$16.116$\,m.
\cref{app:outdoor} gives all conditions and the full $74$-scan coverage check.

\paragraph{Limitations.} Local donors can cross an occlusion boundary. The physical
extent of a pixel radius varies with calibration and range. On HouseCat6D at VGA,
scaling the gate from $8$ to $4.59$ pixels raises Boundary-F from $18.94$ to
$22.25$, still below the zero-input score of $24.29$ (\cref{tab:housecat-classical}).
Full UOIS-Net-3D changes from $84.01$ to $83.16$ Object-F on native OSD and from
$70.00$ to $82.97$ under added missingness (\cref{tab:uois-transfer}). The separate
SalsaNext experiment loses mIoU (\cref{tab:salsa}). Finally, matching a frame's
overall loss rate misses material-dependent failures. In four ClearGrasp pairs,
observed and generated loss on transparent objects average $49.98\%$ and $4.34\%$,
respectively (\cref{tab:transparent-depth}).

\section{Conclusion}
\label{sec:interpretation}

In the tested frozen pipelines, the spatial assignment of XYZ vectors changes
how instances are separated. Benchmark comparisons should report the invalid-input
convention, the source and achieved severity of missingness, and the support used for
filtering. Sensor-specific confidence screening or depth correction can precede
\textsc{ProxFill}. The calibration controls in \cref{app:sensor-composition} motivate
testing both stages together under measured changes in illumination, range and material.

\clearpage
\subsection*{AI use statement}

We used generative AI to refine hypotheses, design experiments, implement methods and
evaluation code, generate synthetic masks, format data, and analyze and interpret results.
It also assisted with notation, literature searches, writing, translation, figures and layout.
We checked results against archived runs and tested the inpainting hypothesis by
disabling it in DA-Fusion (\cref{tab:inpaint}). The authors take responsibility for
all text, claims and artifacts, including AI-assisted work.

\paragraph{Ethics statement.}
Copying a point across an object boundary could mislead a grasp planner. The original
validity mask distinguishes measured returns from copied values.

\paragraph{Reproducibility statement.}
The code implements filling, corruption, table checks and paired UCN inference.
\cref{sec:method,app:protocol-detail,app:control-new,app:tof,app:matched-depth}
detail the protocols. Table checks use archived records. Inference requires the
datasets, upstream code and checkpoint.

\setlength{\bibsep}{1.6pt plus .25pt}
\bibliographystyle{iclr2027_conference}
\pdfbookmark[1]{References}{bibrefs}
\bibliography{references}

\clearpage
\appendix
\input{appendix}
\input{controlled_experiments}
\input{sensor_evidence}

\input{calibration}
\input{transfer_checks}

\end{document}

%% file: authors.tex
\newcommand{\AuthorMetadata}{Yucheng Xiao, Tinghe Zhang, Haojia Xiang, Shilei Chen, Jiaxing Li, Jiaheng Chen}
\newcommand{\AuthorBlock}{\textbf{\makebox[118pt][l]{\mbox{\href{https://openreview.net/profile?id=~Yucheng_Xiao2}{Yucheng Xiao}\textsuperscript{1,3}}}\makebox[118pt][l]{\mbox{\href{https://openreview.net/profile?id=~Tinghe_Zhang3}{Tinghe Zhang}\textsuperscript{1,2}}}\makebox[118pt][l]{\mbox{\href{https://openreview.net/profile?id=~Haojia_Xiang2}{Haojia Xiang}\textsuperscript{3}}}}\\
\textbf{\makebox[118pt][l]{\mbox{\href{https://openreview.net/profile?id=~Shilei_Chen1}{Shilei Chen}\textsuperscript{3}}}\makebox[118pt][l]{\mbox{\href{https://openreview.net/profile?id=~Jiaxing_Li9}{Jiaxing Li}\textsuperscript{1,3}}}\makebox[118pt][l]{\mbox{\href{https://openreview.net/profile?id=~Jiaheng_Chen2}{Jiaheng Chen}\textsuperscript{1,3*}}}}\\
{\normalfont\small\textsuperscript{1}Northeastern University, China}\\
{\normalfont\small\textsuperscript{2}Institute of Automation, Chinese Academy of Sciences}\\
{\normalfont\small\textsuperscript{3}Harbin Institute of Technology, Shenzhen}\\
{\normalfont\small \makebox[192pt][l]{\makebox[42pt][l]{Y.~Xiao}\href{mailto:yuchengxiao264@gmail.com}{\texttt{yuchengxiao264@gmail.com}}}\makebox[192pt][l]{\makebox[42pt][l]{T.~Zhang}\href{mailto:zhangtinghe5@gmail.com}{\texttt{zhangtinghe5@gmail.com}}}}\\
{\normalfont\small \makebox[192pt][l]{\makebox[42pt][l]{J.~Li}\href{mailto:20237096@stu.neu.edu.cn}{\texttt{20237096@stu.neu.edu.cn}}}\makebox[192pt][l]{\makebox[42pt][l]{J.~Chen\textsuperscript{*}}\href{mailto:20236778@stu.neu.edu.cn}{\texttt{20236778@stu.neu.edu.cn}}}}\\
{\normalfont\small\textsuperscript{*}Corresponding author}}
\newcommand{\ProjectLink}{\url{https://github.com/xiao-zi-chen/ProxFill}}

%% file: controls/attribution_combined.tex
\begin{table}[t]
\centering\small
\caption{Attribution on OSD111 with three inference seeds. Panel A gives
Object-F\,/\,Boundary-F scores (\%); panel B gives paired changes (percentage points)
under fixed prediction/support references. Requested $20\%$ removal achieves $20.13\%$.
Filter on/off reuses the same raw predictions.}
\label{tab:control-factorial}
\label{tab:fixed-reference}
\begin{tabular}{lcc}
\toprule
Input or contrast & Clean & $+20\%$ removal \\
\midrule
\multicolumn{3}{l}{\emph{A. Filling $\times$ filtering: scores (\%)}} \\
Zero XYZ / on & 86.41\,/\,67.46 & 70.96\,/\,47.64 \\
Zero XYZ / off & 82.00\,/\,58.03 & 70.51\,/\,45.95 \\
ProxFill / on & 89.12\,/\,74.59 & 88.57\,/\,73.03 \\
ProxFill / off & 89.10\,/\,74.54 & 88.47\,/\,72.68 \\
\midrule
\multicolumn{3}{l}{\emph{B. Fixed-reference attribution: changes (pp)}} \\
Change predictions; pre-fill support & +2.915\,/\,+7.433 & +5.747\,/\,+17.597 \\
Change support; filled predictions & -0.210\,/\,-0.302 & +11.862\,/\,+7.792 \\
Change predictions and support & +2.705\,/\,+7.132 & +17.609\,/\,+25.389 \\
Prediction--support interaction & +4.205\,/\,+9.124 & +12.313\,/\,+9.484 \\
\bottomrule
\end{tabular}
\end{table}

%% file: appendix.tex
\raggedbottom
\setlength{\belowcaptionskip}{5pt}
\renewcommand{\arraystretch}{1.12}
\section*{Appendix}

\FloatBarrier
\Needspace{5\baselineskip}
\section{More qualitative examples}
\label{app:gallery}

Every panel below is a real frame, rendered by the same script and selected the same way: the
frames on which the published pipeline and \textsc{ProxFill} disagree most, out of the first
$111$ (OSD) or $120$ (OCID) of the split. Columns are RGB; the pixels where the sensor
returned nothing; ground truth; the published pipeline; \textsc{ProxFill}.

\begin{figure}[H]
\centering
\includegraphics[width=\textwidth]{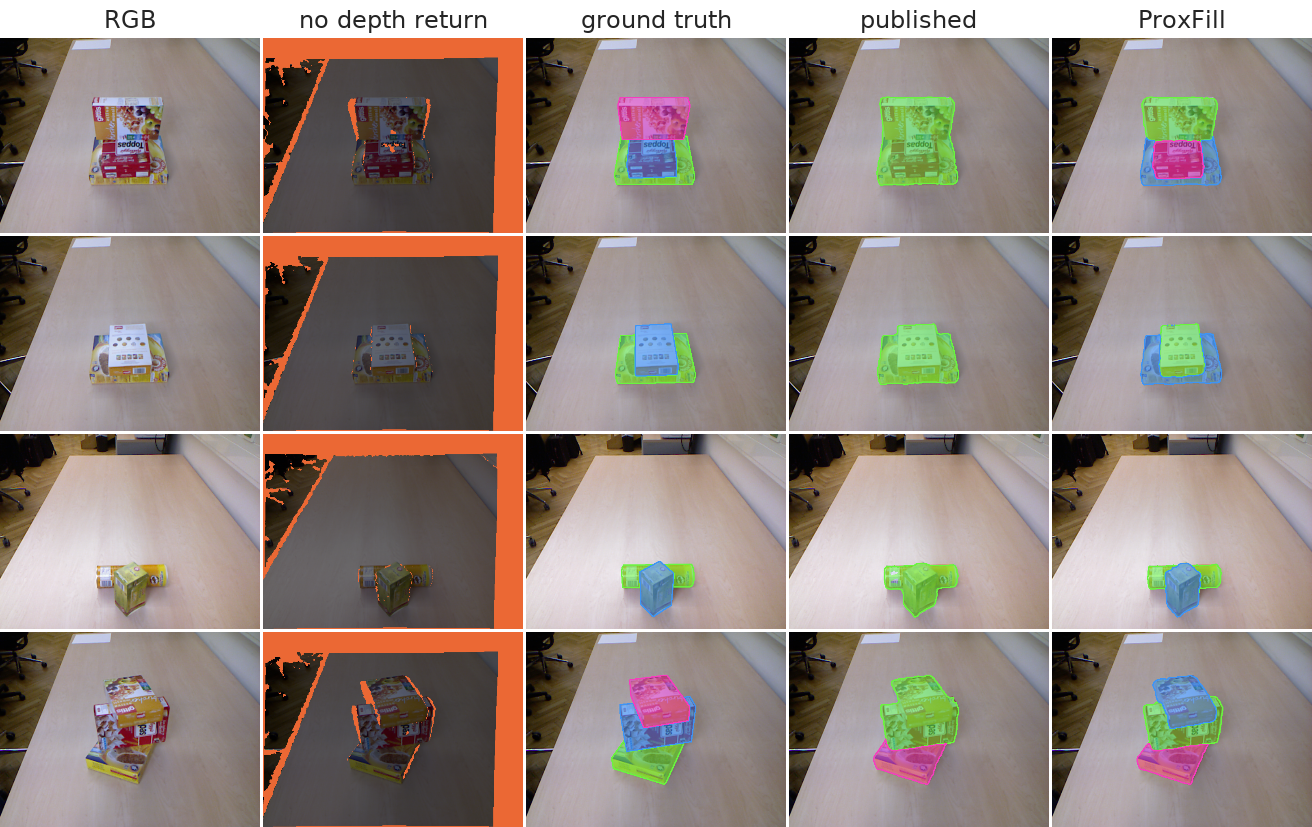}
\caption{\textbf{Unmodified OSD, no added degradation.} This is the figure to read if the
concern is that our corruption generator manufactures the effect. Nothing is corrupted here:
the invalid pixels are the ones the sensor itself failed to return, and the published pipeline
still merges touching objects across them. Object-F per row: $45.08\!\to\!95.45$,
$51.05\!\to\!95.89$, $59.59\!\to\!95.52$, $65.14\!\to\!95.87$.}
\label{fig:gallery_clean}
\end{figure}

\begin{figure}[H]
\centering
\includegraphics[width=\textwidth]{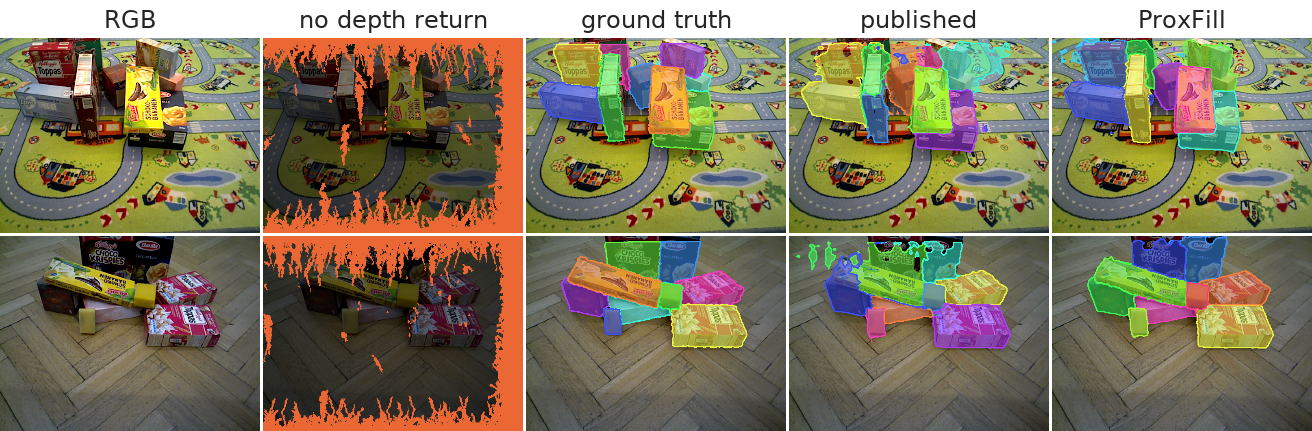}
\caption{OCID, $+20\%$ added missing depth. OCID's dropouts concentrate at the frame border
($7.10\times$ border affinity), so the published pipeline survives clean input and loses
objects only once degradation reaches the surfaces themselves. Object-F per row:
$64.72\!\to\!91.56$, $78.92\!\to\!95.87$.}
\label{fig:qualocid}
\end{figure}

\begin{figure}[H]
\centering
\includegraphics[width=\textwidth]{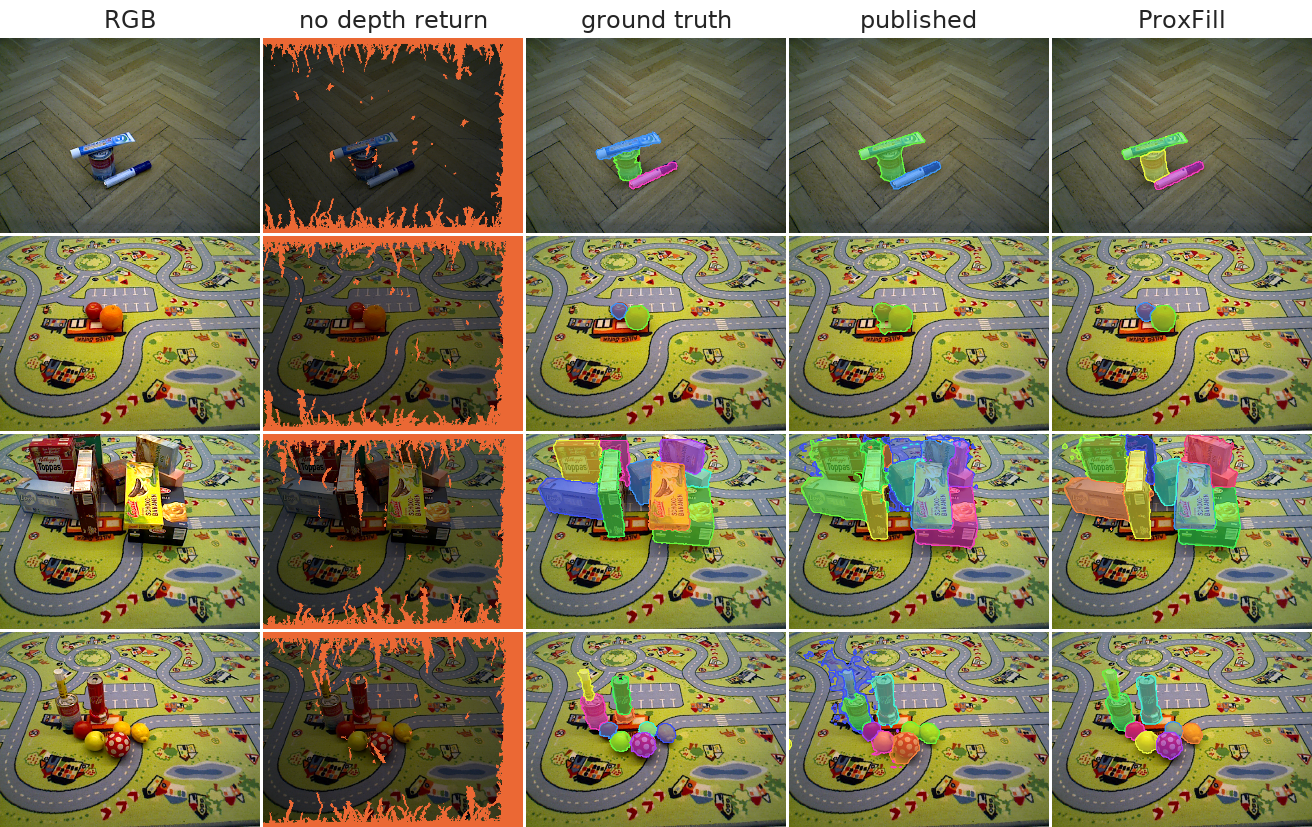}
\caption{OCID, $+10\%$ added missing depth --- half the severity of \cref{fig:qualocid}, and
the failure is already present. Object-F per row: $61.02\!\to\!93.91$, $59.78\!\to\!92.22$,
$62.94\!\to\!91.57$, $66.99\!\to\!87.72$.}
\label{fig:gallery_ocid10}
\end{figure}

\begin{figure}[H]
\centering
\includegraphics[width=\textwidth]{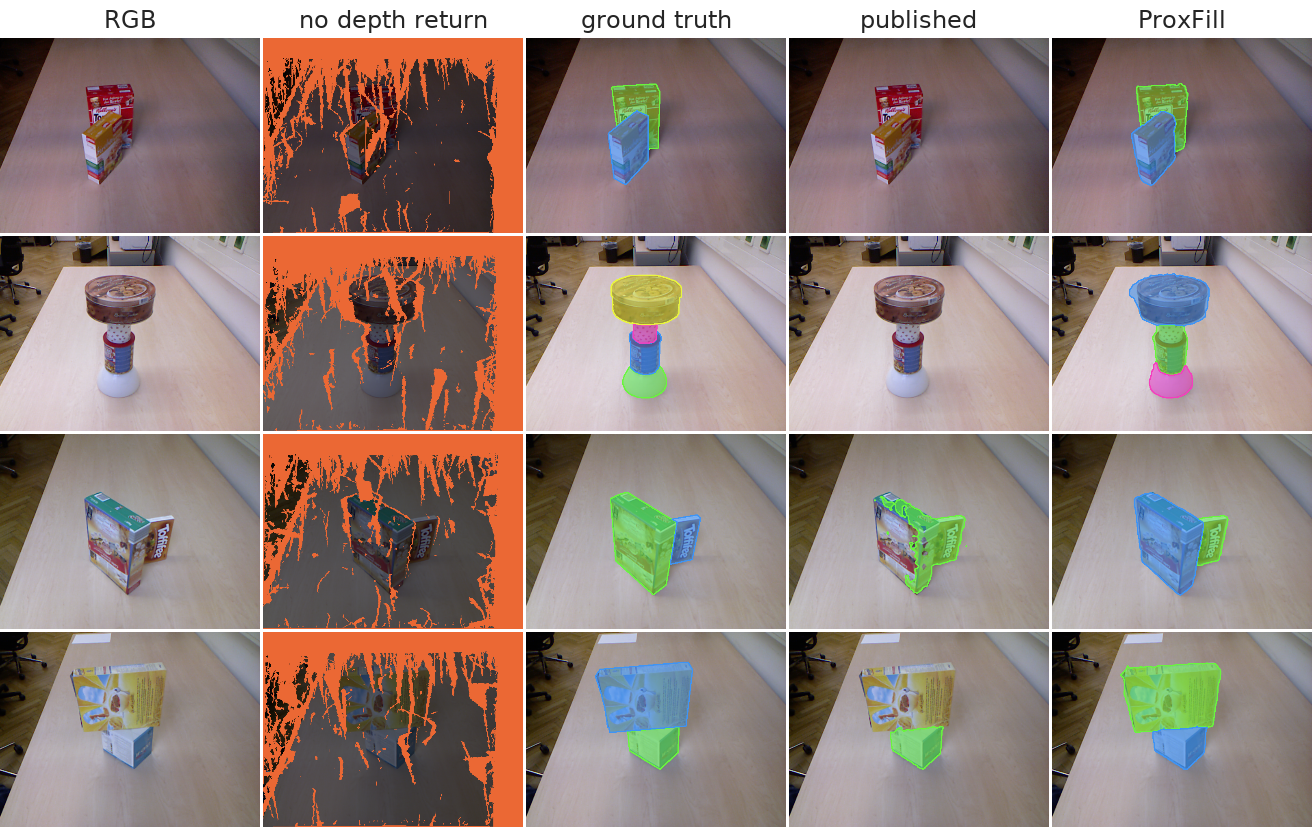}
\caption{OSD, $+20\%$ added missing depth. The first two rows are frames where the published
pipeline returns \emph{no} instances at all and scores $0.00$: the depth-validity post-filter
deletes every mask, because every mask sits on invalid depth. Object-F per row:
$0.00\!\to\!95.60$, $0.00\!\to\!88.50$, $24.34\!\to\!96.93$, $35.44\!\to\!97.59$.}
\label{fig:gallery_osd20}
\end{figure}

\FloatBarrier
\FloatBarrier
\Needspace{5\baselineskip}
\section{Archived image-level uncertainty}

The threshold is fixed before any frame in this section is scored. OCID ARID10 is used
for selection; ARID20, YCB10 and the full OSD-111 set are reserved for evaluation. The
two OCID sub-collections share a sensor with the selection split, while OSD supplies
the cross-dataset test. We keep the sub-collections separate so that pooling cannot
hide which part of OCID carries a gain.

\begin{table}[H]
\centering
\caption{Archived image-level intervals from a separate recorded run. $\Delta$ over the published pipeline, paired image-level
bootstrap, $10{,}000$ resamples. $\tau{=}8$ was selected on OCID ARID10, which appears in no
row here. OCID is shown both split by sub-collection and pooled, so the pooling can be seen
not to be hiding a weak member; YCB10 carries a different object inventory from the ARID
splits. On clean OCID, the separate Object-F and F@75 intervals include zero; Boundary-F
and pooled Object-F remain positive. These pointwise image-level intervals omit scene
dependence; use the whole-cluster analysis in \cref{app:control-new} for scene uncertainty.}
\label{app:sig}
\small
\begin{tabular}{@{}ll ll@{}}
\toprule
Held-out split (frames) & Metric & clean $\Delta$ (95\% CI) & $+20\%$ $\Delta$ (95\% CI) \\
\midrule
OSD-111 (111) & Obj-F & $+2.86$ $[+1.52, +4.49]$ & $+18.24$ $[+14.29, +22.53]$ \\
 & Bnd-F & $+7.19$ $[+4.70, +9.98]$ & $+25.64$ $[+21.94, +29.56]$ \\
 & F@75 & $+5.10$ $[+1.97, +8.92]$ & $+30.56$ $[+23.90, +37.30]$ \\
\addlinespace[2pt]
OCID ARID20 (1{,}066) & Obj-F & $+0.32$ $[-0.02, +0.67]$ & $+2.77$ $[+2.22, +3.27]$ \\
 & Bnd-F & $+0.74$ $[+0.42, +1.06]$ & $+8.47$ $[+7.83, +9.05]$ \\
 & F@75 & $+0.25$ $[-0.20, +0.70]$ & $+4.58$ $[+3.77, +5.36]$ \\
\addlinespace[2pt]
OCID YCB10 (504) & Obj-F & $+0.11$ $[-0.11, +0.35]$ & $+3.92$ $[+3.27, +4.61]$ \\
 & Bnd-F & $+0.69$ $[+0.30, +1.10]$ & $+9.73$ $[+8.71, +10.83]$ \\
 & F@75 & $-0.41$ $[-1.20, +0.35]$ & $+5.65$ $[+4.06, +7.30]$ \\
\addlinespace[2pt]
OCID pooled (1{,}570) & Obj-F & $+0.25$ $[+0.01, +0.51]$ & $+3.14$ $[+2.72, +3.55]$ \\
 & Bnd-F & $+0.72$ $[+0.47, +0.98]$ & $+8.87$ $[+8.33, +9.40]$ \\
 & F@75 & $+0.04$ $[-0.35, +0.44]$ & $+4.92$ $[+4.17, +5.67]$ \\
\bottomrule
\end{tabular}
\end{table}

\paragraph{What is resampled.} For each image we subtract the published score from the
score with $\tau=8$. We resample those paired differences $10{,}000$ times with
replacement, using NumPy seed $7$, and report the $2.5$th and $97.5$th percentiles of
the bootstrap means. Images, rather than instances, are the sampling unit. These are
pointwise intervals without a multiple-comparison correction; they also do not model
dependence between successive frames in the same scene. Thus the small clean OCID
effect deserves more caution than the large degraded-depth gains.

\paragraph{A separate source of variation.} Resampling images does not measure inference
nondeterminism. We therefore also repeat inference on the same frames. The torch stream
is reset before each archived UCN variant. The public clustering implementation also
uses NumPy, so these repeats do not isolate CUDA reductions as the cause of mask changes.
The new controls reset both NumPy and torch. \cref{tab:repeatability} reports the paired quantity across runs.
The OSD summary uses five archived repetitions; OCID uses three repetitions on a
$400$-frame subset of the held-out collection.

\input{appendix_tables/repeatability}

\FloatBarrier
\FloatBarrier
\Needspace{5\baselineskip}
\section{Where the invalid points are put}
\label{app:encoding-detail}

The placement experiment holds the checkpoint, RGB image and input invalid mask fixed.
The depth-validity filter is disabled for every variant: its decision depends on
$z\le0$, so retaining it would make a change of sentinel also a change of post-processing.
This is why the absolute scores here differ from the filtered pipeline in the main table.

\begin{table}[H]
\centering
\caption{Where the invalid points are put, UCN on OSD-111, post-filter disabled. Same invalid
input pixels in every row. Median-plane and shuffled placements use the target camera
ray, while ProxFill copies the neighbouring XYZ vector. \textsc{shuffled} carries \textsc{ProxFill}'s own depth values permuted across pixels, so
it preserves the depth multiset, including zeros, while changing spatial assignment
and ray coordinates. Object-F\,/\,Boundary-F.}
\label{app:sentinel}
\small
\begin{tabular}{@{}l l cc@{}}
\toprule
Placement of invalid points & what it is & clean & $+20\%$ \\
\midrule
$\mathrm{XYZ}=(0,0,0)$ & camera-centre coordinate & 81.65\,/\,57.80 & 70.19\,/\,45.33 \\
plane at median depth & coherent surface, wrong place & 85.61\,/\,67.32 & 62.54\,/\,39.25 \\
\textsc{shuffled} & right depths, wrong pixels & 86.09\,/\,70.85 & 64.04\,/\,42.41 \\
\textsc{ProxFill} & local donor XYZ & \best{89.10\,/\,74.34} & \best{88.65\,/\,72.94} \\
\bottomrule
\end{tabular}
\end{table}

\paragraph{What each control changes.} The median-plane control assigns the frame's
median valid depth to every invalid pixel, then recovers XYZ on that pixel's camera ray.
Intrinsics are fitted from the valid points of the same frame. The shuffled control
first constructs ProxFill's depth values, including the zeros left in wide holes,
permutes that multiset across the original invalid pixels, and backprojects the result.
ProxFill itself copies the full XYZ vector of its selected neighbour. The shuffled
comparison therefore changes both the locations of remaining zeros and the target-ray
coordinates; it tests spatial assignment broadly, rather than isolating a single factor.

\paragraph{The implementation.} The organized tensor has shape $3\times H\times W$.
After the benchmark loader replaces NaNs, a point is invalid when its $z$ channel is
nonpositive. OpenCV's labelled L2 distance transform uses a $5\times5$ chamfer mask;
the resulting approximation to Euclidean pixel distance supplies both the threshold
and the source labels. All three coordinates come from the same measured source point.
Measured points and all unselected entries retain their loaded XYZ. In particular,
OCID native finite X/Y at zero depth remain unchanged outside the fill mask.

\begin{quote}
\small
\begin{verbatim}
invalid = xyz[2] <= 0
out = xyz.copy()
if invalid.any() and not invalid.all() and tau > 0:
    distance, labels = labelled_L2_transform(invalid)
    target = invalid & (distance <= tau)
    source = valid_pixel_lookup(labels[target])
    out[:, target] = xyz[:, source]
return out
\end{verbatim}
\end{quote}

The early return handles empty and fully invalid inputs without inventing a source
measurement. Setting $\tau=0$ disables filling; an effectively infinite threshold fills
every invalid pixel whenever at least one valid measurement exists. The radius is in
image pixels, so resolution is part of the protocol. No RGB, predicted mask, ground-truth
label or trained parameter enters the fill decision.

\input{appendix_tables/matched_controls_section}

\FloatBarrier
\FloatBarrier
\Needspace{5\baselineskip}
\section{Cross-backbone transfer under degradation}

The transfer test uses the same $\tau=8$ on both official MSMFormer checkpoints, with
the original predictor settings. No threshold is selected on OSD. We report all three
metrics below so that stability in Object-F can be checked against boundaries and the
fraction of objects recovered above the $0.75$ overlap threshold.

\input{appendix_tables/msm_complete}

Between clean input and $+20\%$, the published base and crop models lose $14.51$ and
$15.05$ Object-F, respectively. Their ProxFill counterparts change by $-0.63$ and
$+0.17$. Unconditional filling improves both pipelines, but the distance gate retains
an advantage at each recorded severity. All rows within a stage use the same weights;
the base and crop stages remain distinct inference configurations.

\input{appendix_tables/uois_transfer_section}

\input{appendix_tables/housecat_transfer_section}

\FloatBarrier
\FloatBarrier
\Needspace{5\baselineskip}
\section{Per-frame cost}

The timing experiment measures one stage at a time. Each stage receives three warm-up
calls and ten timed repeats on each of twenty OSD frames. CUDA is synchronized before
and after timed calls; the fill itself runs on CPU. We first average repeats within a
frame, then compute the mean and standard deviation across frames.

\input{appendix_tables/timing}

The totals quoted in the paper are sums of these measured stage means:
\begingroup
\large
\begin{align*}
T_{\mathrm{published}} &= 8.94 + 47.27 + 28.52 = 84.73\,\mathrm{ms},\\
T_{\mathrm{ProxFill}} &= 6.94 + 8.94 + 47.27 = 63.15\,\mathrm{ms}.
\end{align*}
\endgroup
They exclude dataset loading, file decoding and a separately measured crop-refinement
pass. The reduction is $25.5\%$ of the original stage sum. Keeping the filter is a
separate operating point: the clean accuracy tables retain it, while the faster pipeline
removes it. The recorded UCN+ ablation changes Object-F by $-0.15$ when it is removed.

\Needspace{6\baselineskip}
\FloatBarrier
\Needspace{5\baselineskip}
\section{Gain stratified by invalid depth on objects}
\label{app:strat-sec}

The stratification asks where the gain occurs, using the fraction of ground-truth object
pixels that have invalid depth. Ground truth is used only for this analysis. The pooled
$261$ frames comprise $111$ OSD frames and $150$ held-out OCID frames; the bin boundaries
below are printed to three decimals so that the $0.005$ cut is explicit.

\begin{table}[H]
\centering
\caption{Gain by invalid fraction inside ground-truth objects, $261$ held-out frames, clean input. Paired bootstrap, $10{,}000$ resamples.}
\label{tab:strat}
\small
\begin{tabular}{lcccc}
\toprule
Object-region invalid & frames & published & \textsc{ProxFill} & $\Delta$ (95\% CI) \\
\midrule
$[0.000, 0.005)$ & 154 & 86.69 & 87.34 & $+0.65$ $[-1.42, +2.95]$ \\
$[0.005, 0.020)$ & 38 & 87.74 & 91.59 & \best{$+3.85$ $[+0.69, +7.77]$} \\
$[0.020, 0.040)$ & 50 & 85.12 & 88.30 & \best{$+3.17$ $[+1.42, +5.41]$} \\
$[0.040, 1.000]$ & 19 & 84.73 & 86.23 & $+1.50$ $[-0.62, +3.65]$ \\
\bottomrule
\end{tabular}
\end{table}

The original image-bootstrap intervals are retained; they are not scene-cluster
intervals. The lowest bin mixes $150$ OCID and four OSD frames; all other bins contain
OSD only. Correcting the original distinct-rank treatment of ties using average ranks
changes pooled Spearman from $+0.309$ to $+0.333$ (Pearson $+0.048$). Within OSD,
Spearman is $-0.008$ and Pearson $-0.083$; OCID correlations are undefined because
missingness is constant. The $19$ OCID records with zero stored object count have
zero-coded overlap and zero gain; a conditional object-region fraction is undefined
there. Retaining them reproduces the historical table. Restricting descriptively to
$242$ positive-count records gives Spearman $+0.324$ (Pearson $+0.041$). These diagnostics
establish neither a monotonic within-dataset gain nor a deployment threshold.

\FloatBarrier
\FloatBarrier
\Needspace{5\baselineskip}
\section{\texorpdfstring{$\tau$}{Tau} sensitivity in full}
\label{app:tausweep-sec}

Selection and diagnosis are separate experiments. The original search uses $120$
ARID10 frames and six candidates; it maximizes the mean of clean and $+20\%$ Object-F.
Let $\bar F_{\mathcal D}(t,s)$ denote mean Object-F on these development frames at
radius $t$ and severity $s$. For $\mathcal T=\{0,2,4,8,16,\infty\}$, we select
\begin{equation}
\tau^\star=\operatorname*{arg\,max}_{t\in\mathcal T}
\frac{\bar F_{\mathcal D}(t,0)+\bar F_{\mathcal D}(t,0.2)}{2}=8.
\label{eq:tau-selection}
\end{equation}
Both conditions choose $8$ in this run; no held-out score enters the objective.

\input{appendix_tables/tau_selection}

The later sweep adds intermediate and larger radii and uses $200$ ARID10 frames.
It is a sensitivity check, not a second selection step. The value $8$ is retained even
though $10$ has the best mean in this larger ARID10 run. The held-out OSD sweep is
reported in the same table for diagnosis only.

\input{appendix_tables/tau_complete}

On the mean criterion, $8$ is within $0.10$ points of the best ARID10 value and has
the best OSD value. Individual-condition maxima differ: OSD clean peaks at $16$,
whereas OSD at $+20\%$ peaks at $6$. The conclusion is a useful range around the
selected radius, rather than a unique optimum for every condition.

\FloatBarrier
\FloatBarrier
\Needspace{5\baselineskip}
\section{Learned alternatives, in full}
\label{app:learned}

The three learned alternatives test different decisions: which predicted instances to
keep, what depth to reconstruct, and which invalid components to fill. Their fitting
domains and evaluation units differ, so the comparisons below state each protocol
explicitly. In particular, ARID10 is the fitting domain for depth completion and hole
classification; its scores are not held-out results for those learners.

\subsection{A per-instance gate}

The gate replaces a hand-tuned keep/drop decision with logistic regression over $21$
descriptors: size and objectness, boundary agreement with depth and RGB, planar-fit
residual, depth range, and the valid-pixel ratio used by the original filter. It is fitted
on UOAIS-Sim predictions: $400$ frames under five fitting conditions produce $2{,}000$
image-condition records and $28{,}268$ instances. The decision threshold is $0.05$,
selected on the fitting source by clean and macro degraded Object-F.

\input{appendix_tables/instance_gate}

These archived tests use DA-Fusion predictions under the earlier diagnostic conditions:
independent removal at $10\%$ and $25\%$, depth noise, two image shifts, a central hole,
and depth dropout. They are retained as a negative result for post-hoc instance selection,
not substituted for the empirical robustness protocol. The fitting source labels $94.9\%$
of instances worth keeping; that decision is much less frequent on OSD. The gate loses to
keeping all instances on both real collections, even though its fitting performance is high.

\subsection{A learned depth-completion front-end}

The completion model has $108{,}196$ parameters. Its input is nearest-filled XYZ,
validity, log distance to the nearest measurement, and RGB. Six $3\times3$ convolution
blocks use width $48$, GroupNorm and GELU, with dilations $(1,2,4,8,16,1)$.
Separate heads predict an XYZ residual and a confidence. The residual head starts at
zero, and measured pixels are copied through unchanged by construction.

The fitting source is $400$ ARID10 frames. The empirical generator removes valid
measurements, and supervision is restricted to those removed returns; native holes have
no target. The training objective combines scene-normalized masked $L_1$ with $0.1$
times a confidence binary cross-entropy. The confidence target decreases with the
model's detached reconstruction error. The training script uses AdamW, a cosine schedule
and gradient clipping; its defaults are batch size $2$, learning rate $2\times10^{-4}$,
weight decay $10^{-4}$ and $4{,}000$ iterations.

\input{appendix_tables/made_complete}

The full confidence sweep matters. At $c=0.8$, completion slightly exceeds the scalar
on degraded ARID10 ($87.06$ versus $86.93$), which is its fitting domain. Every tested
threshold remains below ProxFill on both held-out sets, under both conditions. Thus the
held-out conclusion does not depend on choosing an inconvenient confidence threshold.
The recorded lower masked depth error also measures reconstruction, not instance
segmentation; the two objectives need not choose the same repair.

\Needspace{6\baselineskip}
\subsection{A utility-supervised hole classifier}

This learner supervises the fill decision directly. It uses $4{,}072$ connected invalid
components from $120$ ARID10 frames at clean, $+10\%$ and $+20\%$ severity. A label is
the sign of the Object-F change obtained by filling a component while retaining the
reference decisions for all others. Each example is weighted by the absolute change,
floored at $10^{-4}$, so nearly neutral components do not dominate the objective.

The twelve descriptors cover area, distance to valid pixels, aspect ratio, solidity,
border contact, rim depth statistics, rim validity, RGB variation and image position.
The gradient-boosted model uses $200$ depth-$3$ trees and learning rate $0.05$.
It reaches $0.957$ weighted accuracy in sample, against $0.766$ for the component
threshold. With all components and severities from the same frame assigned to the same
cross-validation group, the recorded five-fold accuracy is $0.730$.

This is a decision-accuracy diagnostic, not an Object-F score of a deployed segmentation
pipeline. It shows that fitting the available component descriptors is easy, while
transferring that decision to unseen frames is harder. The depth discontinuity across
the rim is informative, but the tested learner does not turn that feature into an
improvement over the scalar under the grouped evaluation.

\FloatBarrier
\FloatBarrier
\Needspace{5\baselineskip}
\section{The gain is not post-hoc mask editing}
\label{app:mask-edit}

A reader may reasonably suspect that a few points of segmentation gain come from
cleaning up an existing instance set. We therefore evaluate simple edits with ground
truth available to the decision maker. On UCN's archived OSD-111 predictions, greedy
instance dropping gains $0.83$ Object-F. A drop/merge search on a separate $40$-frame
OCID subset gains $0.10$. These are different evaluation sets, so the two numbers are
not nested bounds on one experiment.

The metric for a chosen subset is exact: it follows from the pixel contingency table
and reproduces the reference evaluator on the archived outputs. The search over subsets
is greedy, however, so exact scoring does not make it an exhaustive oracle. The small
gains characterize the editing procedures tested. They do not exclude stronger boundary
refiners, which can be complementary to changing the input.

\paragraph{Room in the fill decision.} A separate experiment searches decisions over
connected invalid components. It starts by filling a whole component when its maximum
distance to a valid pixel is at most $8$. This component-level starting policy differs
from the pixelwise ProxFill rule at the rims of large holes. We retain that distinction
when reporting the recorded search gains.

\input{appendix_tables/hole_search}

The search considers up to the $20$ largest components of at least $16$ pixels, makes
up to two passes, and accepts a flip only when measured Object-F improves. Each split
uses $60$ evenly spaced frames, chosen independently of the larger benchmark runs.
These scores are therefore paired within the row and should not be subtracted from
absolute scores in other tables. The search also uses ground truth and repeated model
calls, so it is a diagnostic rather than a deployable method. Its $0.53$--$5.81$ point
gains establish attainable improvement for the tested component policy; a greedy search
is not a proof of the global optimum.

\FloatBarrier
\FloatBarrier
\Needspace{5\baselineskip}
\section{Corruption generator and evaluation details}
\label{app:protocol-detail}

\paragraph{What enters the shape bank.} We use $8$-connected components of the native
invalid mask. Components smaller than $4$ pixels are left native but are not resampled.
A component whose bounding rectangle covers more than a quarter of the frame is also
excluded. The retained binary patches carry their source-frame index. A $30\times40$
grid accumulates the invalid-pixel frequency and supplies a normalized placement prior.
Neither operation uses object labels.

\paragraph{How a corrupted frame is formed.} A sampled patch is mirrored horizontally
with probability $0.5$, then placed at a location drawn from the coarse prior. Placement
is clamped so that the patch stays within the frame. Only newly covered valid pixels
count toward the severity budget; existing invalid pixels remain invalid. We stop when
the budget is reached or the placement-attempt limit is hit. Whole patches are pasted,
so the achieved fraction can exceed the request slightly or undershoot it when the
attempt cap is exhausted. The ARID10-only transfer undershoots are reported in
\cref{app:control-new}. Let $\mathcal V_0$
be the originally valid pixel set, $\mathcal M_{\mathrm{add}}$ the union of pasted masks,
and $\rho_0$ the native invalid fraction. The achieved severity and final invalid fraction are
\begin{equation}
\hat s=\frac{|\mathcal M_{\mathrm{add}}\cap\mathcal V_0|}{|\mathcal V_0|},\qquad
\rho_{\mathrm{final}}=\rho_0+(1-\rho_0)\hat s.
\label{eq:achieved-severity}
\end{equation}
Thus the target $s$ refers to additional loss among valid pixels, not total missingness.
For a fully invalid frame we set $\hat s=0$ and leave the input unchanged.

\input{appendix_tables/calibration_both}

The validator uses $60$ frames per dataset, with $1{,}419$ retained OSD shapes and
$244$ OCID shapes. Border affinity divides invalid frequency in the outer $12$-pixel
band by invalid frequency over the frame. The paired empirical and i.i.d.\ masks use
the same target added fraction. Native masks have a smaller total missing fraction
because no additional pixels have been removed.

\paragraph{Source data for the empirical protocol.} The evaluated frame's own patches
are excluded when sampling shapes. The location prior is still estimated from the
dataset's unlabelled depth, including that frame. This is an empirical benchmark
protocol; it is not a corruption model learned entirely from a separate sensor or a
physical rendering of specularity. Training the completion front-end uses an ARID10-only
bank, keeping its fitting corruption separate from held-out scene statistics.

\paragraph{Pairing and record boundaries.} The UCN corruption seed is $20260831$ plus
the dataset frame index, and its inference seed is reset to $20260917$ before each
variant. Variants of a frame receive the same corrupted input. The main robustness grid
uses one run per dataset, whereas the significance, threshold-sweep and repeatability
experiments are separate recorded runs. Inference randomness and different frame subsets
can change their absolute scores; comparisons should use the paired rows
within each experiment. Added tables in this appendix are generated directly from those
archived records, with source hashes retained alongside the LaTeX table files.

%% file: appendix_tables/repeatability.tex
\begin{table}[H]
\centering
\caption{Repeatability of the paired Object-F gain. OSD uses all $111$ frames; OCID uses the same $400$ held-out frames in each repetition. SD is across runs, not a confidence interval across images.}
\label{tab:repeatability}
\small
\renewcommand{\arraystretch}{1.17}
\begin{tabular*}{\textwidth}{@{\extracolsep{\fill}}llrrrr@{}}
\toprule
Split & Severity & Runs & Mean $\Delta$ & SD & Range \\
\midrule
OSD-111 & clean & 5 & +2.89 & 0.168 & $[+2.63, +3.05]$ \\
OSD-111 & $+20\%$ & 5 & +17.79 & 0.636 & $[+17.06, +18.55]$ \\
OCID held out & clean & 3 & +0.17 & 0.035 & $[+0.14, +0.21]$ \\
OCID held out & $+20\%$ & 3 & +3.66 & 0.094 & $[+3.55, +3.73]$ \\
\bottomrule
\end{tabular*}
\end{table}

%% file: appendix_tables/matched_controls_section.tex
\FloatBarrier
\section{Locality with an identical fill mask}
\label{app:matched-controls}

The preceding shuffled-depth experiment moves the zeros that remain after filling.
To isolate spatial assignment, we now freeze ProxFill's filled-pixel set
$T=\{p:z_p\le0,\ d(p)\le8\}$ before constructing any control. Every filled
variant changes exactly $T$: valid measurements and the unfilled hole interiors
remain bitwise unchanged. The input RGB, checkpoint and corruption are shared.

\paragraph{Two matched contrasts.} Shuffling the copied XYZ triplets only within
$T$ preserves the full multiset of three-dimensional points while breaking the
association between a point and its neighbouring image region. A second pair
backprojects either the nearest-neighbour depths or a permutation of those same
positive depths onto the target camera rays. Within this pair, both the fill mask
and depth multiset are identical, and only the depth-to-ray assignment changes.
These interventions retain the original zeros outside $T$.

\input{appendix_tables/matched_controls}

\paragraph{What the controls establish.} On OSD, ray-projected nearest depth and
copied local XYZ give similar accuracy, while both shuffled variants lose ground,
especially with added missing depth. This supports the importance of local
image--geometry correspondence; it does not show that copying the source ray is
necessary. A global permutation is a deliberately strong nonlocal perturbation,
so this comparison does not establish optimality over other local completion rules.

\paragraph{Calibration and repetition.} The OSD camera-ray fit is checked against
valid input points on every frame (maximum residual below $0.1$ pixel). The OCID
organized clouds do not satisfy this pinhole fit to that tolerance, so we report
only the exact XYZ-copy and triplet-shuffle contrast there. No approximate ray
control is treated as exact. The three OSD runs keep the corruption, permutation
and clustering seeds fixed; their standard deviations measure inference variation,
not uncertainty over possible shuffles or scene sampling. No parameter is retuned.

\paragraph{Single-frame diagnostic with the filter retained.}
For the native OSD frame in \cref{fig:method}, we also reran frozen UCN on CPU
with a fixed inference seed. We read out unit embeddings at $(310,195)$ and
$(310,300)$ on different objects. Their cosine similarity is $0.939$ for zero input,
$0.488$ for local copying and $0.953$ after permuting the same $20{,}425$ triplets
among the same targets. These probes do not enter inference. Object-F is $45.08$,
$95.47$ and $45.24$, respectively. The archived local run in \cref{fig:gallery_clean}
scored $95.45$. This frame was selected for a large difference. The multi-frame
comparison in \cref{tab:matched-controls} disables filtering throughout.

%% file: appendix_tables/matched_controls.tex
\begin{table}[H]
\centering\small
\setlength{\tabcolsep}{2.5pt}
\caption{Controls with identical fill masks. OSD cells are mean $\pm$ sample standard deviation across three inference runs on all 111 frames. OCID uses 200 uniformly spaced ARID20/YCB10 frames and one run. All scores are percentages; the depth-validity filter is off throughout.}
\label{tab:matched-controls}
\begin{tabular}{@{}lrrrrrr@{}}
\toprule
& \multicolumn{3}{c}{Clean} & \multicolumn{3}{c}{$+20\%$ missing} \\
\cmidrule(lr){2-4}\cmidrule(lr){5-7}
Placement & Obj-F & Bnd-F & F@75 & Obj-F & Bnd-F & F@75 \\
\midrule
\multicolumn{7}{l}{\textit{OSD-111, three inference repetitions}} \\
Unfilled zeros & $81.82\!\pm\!0.04$ & $57.75\!\pm\!0.17$ & $80.01\!\pm\!0.10$ & $70.38\!\pm\!0.23$ & $45.29\!\pm\!0.11$ & $58.53\!\pm\!0.49$ \\
\textsc{ProxFill}: local XYZ & $88.98\!\pm\!0.17$ & $74.36\!\pm\!0.20$ & $85.37\!\pm\!0.53$ & $88.51\!\pm\!0.11$ & $72.86\!\pm\!0.14$ & $84.86\!\pm\!0.42$ \\
Nearest depth, target ray & $89.15\!\pm\!0.01$ & $74.51\!\pm\!0.02$ & $85.95\!\pm\!0.04$ & $88.71\!\pm\!0.10$ & $73.15\!\pm\!0.04$ & $85.49\!\pm\!0.31$ \\
Shuffled XYZ triplets & $84.91\!\pm\!0.02$ & $67.53\!\pm\!0.33$ & $77.40\!\pm\!0.22$ & $54.60\!\pm\!0.64$ & $34.57\!\pm\!0.62$ & $38.38\!\pm\!0.53$ \\
Shuffled depth, target ray & $85.14\!\pm\!0.22$ & $68.01\!\pm\!0.34$ & $78.37\!\pm\!0.37$ & $57.94\!\pm\!0.17$ & $37.20\!\pm\!0.22$ & $42.68\!\pm\!0.37$ \\
\midrule
\multicolumn{7}{l}{\textit{OCID held out, 200 frames}} \\
Unfilled zeros & 90.12 & 79.34 & 81.93 & 87.16 & 71.14 & 77.56 \\
\textsc{ProxFill}: local XYZ & 90.34 & 79.96 & 82.79 & 89.71 & 78.39 & 82.05 \\
Shuffled XYZ triplets & 90.13 & 78.26 & 82.02 & 82.56 & 63.93 & 71.90 \\
\bottomrule
\end{tabular}
\end{table}

%% file: appendix_tables/msm_complete.tex
\begin{table}[H]
\centering
\caption{MSMFormer on OSD-111 under the empirical protocol. Official checkpoints, the same $\tau=8$, and no retuning. Both stages and all recorded severities are shown; bold marks the ProxFill rows.}
\label{app:msm}
\small
\renewcommand{\arraystretch}{1.17}
\begin{tabular*}{\textwidth}{@{\extracolsep{\fill}}llrrr@{}}
\toprule
Severity & Invalid handling & Object-F & Boundary-F & F@75 \\
\midrule
\multicolumn{5}{l}{\textbf{MSMFormer}} \\
clean & published (zeros) & 82.81 & 60.61 & 79.41 \\
clean & unconditional fill & 87.90 & 74.27 & 84.76 \\
clean & \textsc{ProxFill} & \best{88.85} & \best{75.72} & \best{84.31} \\
\addlinespace[3pt]
$+10\%$ & published (zeros) & 74.66 & 49.74 & 69.55 \\
$+10\%$ & unconditional fill & 87.32 & 72.40 & 85.30 \\
$+10\%$ & \textsc{ProxFill} & \best{88.56} & \best{75.59} & \best{83.58} \\
\addlinespace[3pt]
$+20\%$ & published (zeros) & 68.30 & 42.34 & 57.24 \\
$+20\%$ & unconditional fill & 85.43 & 68.56 & 85.18 \\
$+20\%$ & \textsc{ProxFill} & \best{88.22} & \best{74.01} & \best{84.37} \\
\addlinespace[3pt]
\midrule
\multicolumn{5}{l}{\textbf{MSMFormer+}} \\
clean & published (zeros) & 86.50 & 68.30 & 80.55 \\
clean & unconditional fill & 88.82 & 75.96 & 86.23 \\
clean & \textsc{ProxFill} & \best{89.01} & \best{76.21} & \best{86.20} \\
\addlinespace[3pt]
$+10\%$ & published (zeros) & 82.10 & 63.06 & 72.95 \\
$+10\%$ & unconditional fill & 88.78 & 75.64 & 86.31 \\
$+10\%$ & \textsc{ProxFill} & \best{89.34} & \best{76.64} & \best{86.47} \\
\addlinespace[3pt]
$+20\%$ & published (zeros) & 71.45 & 50.81 & 55.27 \\
$+20\%$ & unconditional fill & 88.27 & 75.18 & 87.27 \\
$+20\%$ & \textsc{ProxFill} & \best{89.18} & \best{76.17} & \best{86.69} \\
\addlinespace[3pt]
\bottomrule
\end{tabular*}
\end{table}

%% file: appendix_tables/uois_transfer_section.tex
\FloatBarrier
\section{Transfer to an independent depth-seeding pipeline}
\label{app:uois-transfer}

UOIS-Net-3D \citep{xie2021uoisnet} provides a different pipeline from UCN and
MSMFormer: a depth-seeding network predicts foreground and centre offsets in 3D,
initial mask processing cleans the clusters, and a separate RGB network refines
the regions. We evaluate both the processed depth masks and the final RGB-refined
output, with the same depth intervention applied before the depth-seeding network.

\input{appendix_tables/uois_transfer}

\paragraph{Weights and settings.} We use the authors' released TOD-trained depth
seeding checkpoint and OID-trained RGB refinement checkpoint. The settings follow
the official example notebook: feature dimension $64$, $200$ mean-shift seeds,
$10$ iterations, bandwidth $0.02$, connected-component tolerance $0.05$, subsampling
factor $5$, and minimum cluster size $500$ pixels. Initial masks use the published
$9\times9$ opening/closing and largest-component processing; refinement uses
$224\times224$ crops with padding fraction $0.25$. Final closing is off for the
OID checkpoint. These predictor settings are held fixed for every depth policy.

\paragraph{Input and comparison boundaries.} RGB uses the official ImageNet
normalization. The organized clouds are in metres; their Y coordinate is reversed
to match the depth-seeding model's documented X-right, Y-up, Z-forward convention.
This conversion is shared by all variants. No additional UCN depth-validity filter
is applied. Ground-truth annotations enter only the common segmentation evaluator.
The corruption, frame selection and $\tau=8$ rule follow the preceding held-out
protocol; nothing is fitted to these frames. Absolute scores should be compared
within each block, since the pipelines use different training and post-processing.

\paragraph{Recovery under missingness.} The full OSD pipeline improves Object-F
from $70.00$ to $82.97$ at $+20\%$ missing depth. The table retains its clean-input
comparison ($84.01\to83.16$) and processed depth-stage results alongside the final
RGB-refined output. Each block is a paired single-run comparison with fixed settings.

%% file: appendix_tables/uois_transfer.tex
\begin{table}[H]
\centering\small
\setlength{\tabcolsep}{6pt}
\caption{Transfer to the official UOIS-Net-3D depth-seeding pipeline. Each block uses the same fixed weights and paired inputs; $\tau=8$ is inherited from OCID ARID10. OSD uses all 111 frames; OCID uses 200 evenly spaced held-out ARID20/YCB10 frames. These are single-run percentages.}
\label{tab:uois-transfer}
\begin{tabular}{@{}lrrrrrr@{}}
\toprule
& \multicolumn{3}{c}{Clean} & \multicolumn{3}{c}{$+20\%$ missing} \\
\cmidrule(lr){2-4}\cmidrule(lr){5-7}
Depth handling & Obj-F & Bnd-F & F@75 & Obj-F & Bnd-F & F@75 \\
\midrule
\multicolumn{7}{l}{\textit{OSD-111: Depth seeding + initial mask processing}} \\
Unfilled zeros & 83.32 & 70.53 & 74.80 & 65.35 & 36.96 & 46.11 \\
\textsc{ProxFill}, $\tau=8$ & 82.67 & 65.74 & 76.02 & 82.16 & 62.22 & 75.20 \\
Unconditional fill & 71.24 & 57.12 & 74.63 & 68.86 & 53.62 & 75.18 \\
\midrule
\multicolumn{7}{l}{\textit{OSD-111: Full pipeline with RGB refinement}} \\
Unfilled zeros & 84.01 & 75.64 & 73.79 & 70.00 & 48.48 & 56.01 \\
\textsc{ProxFill}, $\tau=8$ & 83.16 & 74.02 & 75.51 & 82.97 & 71.24 & 75.13 \\
Unconditional fill & 70.68 & 62.32 & 73.84 & 68.31 & 58.84 & 74.70 \\
\midrule
\multicolumn{7}{l}{\textit{OCID held out (200): Depth seeding + initial mask processing}} \\
Unfilled zeros & 91.35 & 85.53 & 81.17 & 72.47 & 58.23 & 55.32 \\
\textsc{ProxFill}, $\tau=8$ & 89.79 & 82.43 & 78.79 & 87.64 & 79.55 & 78.00 \\
Unconditional fill & 87.88 & 80.46 & 76.16 & 85.69 & 77.38 & 74.89 \\
\midrule
\multicolumn{7}{l}{\textit{OCID held out (200): Full pipeline with RGB refinement}} \\
Unfilled zeros & 89.62 & 82.89 & 80.53 & 75.68 & 63.45 & 60.24 \\
\textsc{ProxFill}, $\tau=8$ & 88.69 & 81.32 & 78.27 & 86.39 & 77.96 & 77.44 \\
Unconditional fill & 87.05 & 79.77 & 76.33 & 84.97 & 76.89 & 74.76 \\
\bottomrule
\end{tabular}
\end{table}

%% file: appendix_tables/housecat_transfer_section.tex
\FloatBarrier
\section{Cross-dataset transfer and image scale}
\label{app:housecat-transfer}

HouseCat6D \citep{jung2024housecat6d} supplies different objects and capture scenes.
We use the released instance masks to score full-frame segmentation of the annotated
objects. Before inference, we select $20$ evenly spaced frame indices from each of
the five official test scenes. This $100$-frame diagnostic is a subset of the
$2{,}929$ test frames, and is not reported as the full test split.

\input{appendix_tables/housecat_transfer}

\paragraph{Inputs and fixed choices.} The predictor receives the complete RGB image
and measured depth; rendered ground-truth depth, pose labels and instance crops are
not used as inputs. Depth is converted from millimetres to metres and backprojected
with the supplied intrinsics. In the instance map, background value $255$ is mapped
to zero and object IDs are checked against scene metadata. The VGA condition uses
area resizing for RGB, nearest-neighbour resizing for depth and labels, and scaled
pixel-centre intrinsics. The native condition keeps the released resolution.
Both use the same UCN checkpoint and $\tau=8$ pixels; the filter threshold $0.8$
is carried over from OSD and is also ablated without another model call.

\paragraph{Resolution-aware evaluation.} At native resolution, Object-F and object
detection improve in all five scenes. The table also reports boundary scores, VGA
results and both filter settings. These comparisons establish the image scale as part
of the operating conditions: resizing changes both the pixel gate's relative reach and
the predictor's image features. Both conditions use measured depth without synthetic
corruption; the paired scale controls are consolidated in \cref{tab:housecat-classical}.

\paragraph{Evaluation population.} The three VGA runs measure inference
variation at fixed frame selection and seeds. Nearby frames within a scene are
dependent, and five scenes provide limited independent coverage; these standard
deviations are not scene-level confidence intervals. The masks originate from a
pose dataset, so these results specifically measure the released annotated objects
in full images. No threshold or checkpoint is selected using this diagnostic.

%% file: appendix_tables/housecat_transfer.tex
\begin{table}[H]
\centering\small
\setlength{\tabcolsep}{3pt}
\caption{HouseCat6D: a fixed 100-frame diagnostic subset (20 frames per test scene). VGA cells show mean $\pm$ sample standard deviation over three runs; native-resolution cells are one run. No setting is selected on these results. The filter threshold is inherited from OSD; ``off'' uses the same predictions before filtering. Scores are percentages.}
\label{tab:housecat-transfer}
\begin{tabular}{@{}lrrrrrr@{}}
\toprule
& \multicolumn{3}{c}{$640\times480$, three runs} & \multicolumn{3}{c}{$1096\times852$, one run} \\
\cmidrule(lr){2-4}\cmidrule(lr){5-7}
Policy / filter & Obj-F & Bnd-F & F@75 & Obj-F & Bnd-F & F@75 \\
\midrule
Zeros / off & $52.60\!\pm\!0.37$ & $24.54\!\pm\!0.16$ & $40.53\!\pm\!0.31$ & 42.63 & 21.42 & 26.30 \\
Zeros / on & $50.80\!\pm\!0.28$ & $24.17\!\pm\!0.20$ & $37.43\!\pm\!0.40$ & 42.03 & 21.16 & 25.90 \\
\textsc{ProxFill} / off & $51.04\!\pm\!0.16$ & $18.45\!\pm\!0.14$ & $45.90\!\pm\!0.26$ & 54.93 & 21.73 & 38.20 \\
\textsc{ProxFill} / on & $51.63\!\pm\!0.12$ & $18.92\!\pm\!0.11$ & $45.90\!\pm\!0.26$ & 55.00 & 21.72 & 38.20 \\
Full fill / off & $48.37\!\pm\!0.36$ & $17.51\!\pm\!0.15$ & $40.93\!\pm\!0.76$ & 48.07 & 16.28 & 35.00 \\
Full fill / on & $48.37\!\pm\!0.36$ & $17.51\!\pm\!0.15$ & $40.93\!\pm\!0.76$ & 48.07 & 16.28 & 35.00 \\
\midrule
\multicolumn{7}{l}{\textit{Per-scene change: ProxFill minus zeros, filter on}} \\
Scene 1 & $+4.11$ & $-3.94$ & $+17.00$ & $+17.55$ & $+0.26$ & $+17.00$ \\
Scene 2 & $-7.75$ & $-9.74$ & $+0.83$ & $+9.57$ & $+1.29$ & $+11.00$ \\
Scene 3 & $+12.12$ & $-1.06$ & $+14.33$ & $+21.26$ & $+1.65$ & $+14.00$ \\
Scene 4 & $+2.01$ & $-3.81$ & $+9.50$ & $+13.57$ & $+2.23$ & $+13.00$ \\
Scene 5 & $-6.36$ & $-7.68$ & $+0.67$ & $+2.89$ & $-2.61$ & $+6.50$ \\
\bottomrule
\end{tabular}
\end{table}

%% file: appendix_tables/timing.tex
\begin{table}[H]
\centering
\caption{Per-frame stage timings over $20$ OSD frames, with $10$ timed repeats and $3$ warm-up calls per stage. SD is across the $20$ per-frame mean times. The UCN backbone has $42{,}635{,}008$ parameters; ProxFill adds none.}
\label{app:cost}
\small
\renewcommand{\arraystretch}{1.17}
\begin{tabular*}{\textwidth}{@{\extracolsep{\fill}}lrr@{}}
\toprule
Stage & Mean (ms) & SD (ms) \\
\midrule
\textsc{ProxFill} (CPU) & 6.94 & 0.81 \\
backbone forward & 8.94 & 0.06 \\
mean-shift clustering & 47.27 & 0.51 \\
depth-validity filter & 28.52 & 3.42 \\
\bottomrule
\end{tabular*}
\end{table}

%% file: appendix_tables/tau_selection.tex
\begin{table}[H]
\centering
\caption{The original $120$-frame ARID10 selection run. The criterion is the mean of clean and $+20\%$ Object-F over the six candidates.}
\label{tab:tau-selection}
\small
\renewcommand{\arraystretch}{1.17}
\begin{tabular*}{\textwidth}{@{\extracolsep{\fill}}lrrr@{}}
\toprule
$\tau$ & clean & $+20\%$ & mean \\
\midrule
$0$ & 87.05 & 84.89 & 85.97 \\
$2$ & 86.78 & 86.07 & 86.43 \\
$4$ & 87.09 & 87.05 & 87.07 \\
$8$ & \best{87.24} & \best{87.17} & \best{87.21} \\
$16$ & 87.00 & 86.03 & 86.52 \\
$\infty$ & 86.81 & 75.55 & 81.18 \\
\bottomrule
\end{tabular*}
\end{table}

%% file: appendix_tables/tau_complete.tex
\begin{table}[H]
\centering
\caption{All fifteen values from the diagnostic sweep. Object-F; mean is the average of clean and $+20\%$. ARID10 uses $200$ frames and OSD uses all $111$. Bold marks the best value in each score column. The selected threshold remains $8$.}
\label{app:tausweep}
\small
\renewcommand{\arraystretch}{1.17}
\begin{tabular*}{\textwidth}{@{\extracolsep{\fill}}lrrrrrr@{}}
\toprule
& \multicolumn{3}{c}{OCID ARID10} & \multicolumn{3}{c}{OSD-111} \\
\cmidrule(lr){2-4}\cmidrule(lr){5-7}
$\tau$ & clean & $+20\%$ & mean & clean & $+20\%$ & mean \\
\midrule
$0$ & 86.75 & 83.94 & 85.34 & 86.35 & 70.29 & 78.32 \\
$1$ & 86.87 & 84.95 & 85.91 & 87.80 & 78.98 & 83.39 \\
$2$ & 86.79 & 85.44 & 86.11 & 87.30 & 84.23 & 85.76 \\
$3$ & \best{86.96} & 85.41 & 86.19 & 89.06 & 87.73 & 88.40 \\
$4$ & 86.76 & 85.95 & 86.36 & 89.02 & 88.08 & 88.55 \\
$6$ & 86.69 & 86.23 & 86.46 & 88.87 & \best{88.91} & 88.89 \\
\textbf{8 (fixed)} & 86.84 & 86.64 & 86.74 & 88.98 & 88.84 & \best{88.91} \\
$10$ & 86.95 & \best{86.72} & \best{86.84} & 88.95 & 88.81 & 88.88 \\
$12$ & 86.86 & 86.64 & 86.75 & 88.96 & 88.45 & 88.71 \\
$16$ & 86.68 & 85.70 & 86.19 & \best{89.09} & 87.95 & 88.52 \\
$20$ & 86.72 & 84.54 & 85.63 & 88.45 & 87.76 & 88.11 \\
$24$ & 86.81 & 84.42 & 85.62 & 88.13 & 86.81 & 87.47 \\
$32$ & 86.47 & 83.36 & 84.92 & 87.72 & 85.66 & 86.69 \\
$48$ & 86.35 & 78.13 & 82.24 & 87.15 & 85.29 & 86.22 \\
$\infty$ & 86.25 & 76.54 & 81.40 & 88.55 & 87.09 & 87.82 \\
\bottomrule
\end{tabular*}
\end{table}

%% file: appendix_tables/instance_gate.tex
\begin{table}[H]
\centering
\caption{The per-instance gate on its original archived prediction sets. Object-F; macro averages the seven non-clean diagnostic conditions. These are post-hoc tests on DA-Fusion predictions, separate from the empirical UCN comparison.}
\label{tab:instance-gate}
\small
\renewcommand{\arraystretch}{1.17}
\begin{tabular*}{\textwidth}{@{\extracolsep{\fill}}llrr@{}}
\toprule
Dataset & Decision & clean & macro \\
\midrule
OSD & keep all instances & 75.72 & 75.45 \\
OSD & learned gate & 74.96 & 74.45 \\
OCID & keep all instances & 84.65 & 84.28 \\
OCID & learned gate & 84.02 & 83.73 \\
\bottomrule
\end{tabular*}
\end{table}

%% file: appendix_tables/made_complete.tex
\begin{table}[H]
\centering
\caption{Depth-completion confidence sweep, Object-F. The completion model is fitted on ARID10; the other two evaluation sets are held out. Confidence $c$ controls which predicted points are accepted. Each row is a paired comparison.}
\label{tab:made-complete}
\footnotesize
\renewcommand{\arraystretch}{1.17}
\begin{tabular*}{\textwidth}{@{\extracolsep{\fill}}llrrrrrr@{}}
\toprule
Split (frames) & Severity & $\tau=8$ & $c=0$ & $0.2$ & $0.4$ & $0.6$ & $0.8$ \\
\midrule
ARID10 (100) & clean & 87.90 & 86.08 & 85.89 & 85.80 & 86.47 & 87.75 \\
ARID10 (100) & $+20\%$ & 86.93 & 80.65 & 80.66 & 81.54 & 85.14 & 87.06 \\
\addlinespace[3pt]
OCID held out (150) & clean & 87.94 & 87.08 & 87.23 & 87.15 & 87.29 & 86.98 \\
OCID held out (150) & $+20\%$ & 88.51 & 86.05 & 86.02 & 85.18 & 85.81 & 85.61 \\
\addlinespace[3pt]
OSD (111) & clean & 89.13 & 87.81 & 86.67 & 87.08 & 88.02 & 86.97 \\
OSD (111) & $+20\%$ & 88.59 & 86.72 & 85.72 & 86.34 & 87.02 & 85.16 \\
\addlinespace[3pt]
\bottomrule
\end{tabular*}
\end{table}

%% file: appendix_tables/hole_search.tex
\begin{table}[H]
\centering
\caption{Ground-truth-guided component search on $60$ frames per split. Cells report Object-F\,/\,Boundary-F; the final column is the paired Object-F gain. The starting policy accepts whole components with maximum distance at most $8$, as specified in the text.}
\label{tab:hole-search}
\small
\renewcommand{\arraystretch}{1.17}
\begin{tabular*}{\textwidth}{@{\extracolsep{\fill}}llrrr@{}}
\toprule
Split & Severity & component threshold & greedy search & $\Delta$ \\
\midrule
OCID held out & clean & 90.25\,/\,80.91 & 90.78\,/\,81.83 & $+0.53$ \\
OCID held out & $+20\%$ & 90.16\,/\,77.50 & 91.90\,/\,81.32 & $+1.74$ \\
OSD & clean & 88.07\,/\,73.53 & 89.75\,/\,78.13 & $+1.68$ \\
OSD & $+20\%$ & 84.04\,/\,69.04 & 89.85\,/\,76.00 & $+5.81$ \\
\bottomrule
\end{tabular*}
\end{table}

%% file: appendix_tables/calibration_both.tex
\begin{table}[H]
\centering
\caption{Generator validation on $60$ frames per dataset at $+10\%$ target severity. Statistics are averaged over frames. Mean area is the mean of each frame's component-area mean, not total invalid pixels divided by the mean number of components.}
\label{tab:calibration-both}
\small
\renewcommand{\arraystretch}{1.17}
\begin{tabular*}{\textwidth}{@{\extracolsep{\fill}}llrrrr@{}}
\toprule
Dataset & Mask & missing & holes/frame & mean area (px) & border affinity \\
\midrule
OSD & native & 24.27\% & 48.9 & 2016.9 & 2.82$\times$ \\
OSD & empirical & 31.98\% & 89.7 & 1175.6 & 2.28$\times$ \\
OSD & i.i.d. & 31.85\% & 14581.6 & 6.7 & 2.25$\times$ \\
\addlinespace[3pt]
OCID & native & 11.45\% & 8.9 & 11865.6 & 7.11$\times$ \\
OCID & empirical & 20.34\% & 32.0 & 2132.0 & 4.34$\times$ \\
OCID & i.i.d. & 20.32\% & 17271.7 & 3.6 & 4.08$\times$ \\
\addlinespace[3pt]
\bottomrule
\end{tabular*}
\end{table}

%% file: controlled_experiments.tex
\FloatBarrier
\Needspace{5\baselineskip}
\section{Controlled evaluation: implementation and complete comparisons}
\label{app:control-new}

These controls use the same strictly loaded public UCN checkpoint on an Ascend 910
server, separately from the archived A800 runs. NumPy and torch seeds are reset.
Classical OSD and independent-source OCID use seeds 20260917--20260919; OSD source
transfer and HouseCat6D use seed 20260917. All selections, masks and settings are
fixed within each experiment. The official loader's native invalid coordinates are
preserved outside the fill target; newly removed positive-depth points are zeroed.
Scores are percentages, averaged equally over frames; filtering is retained unless
specified. Its on/off comparisons reuse raw predictions.

\subsection{Local alternatives and attribution}
\label{app:factorial-reference}
\paragraph{Matched local rules.} Telea uses float32 millimeter depth, radius 3 and
target-ray reprojection. RGB guidance weights up to $32$ nearest valid neighbors
within $8$ pixels, with spatial scale $4$ and color scale $25/255$; weights at most
$10^{-30}$ trigger nearest-depth/target-ray fallback. Gated variants share the same
approximate-L2 target mask and preserve every original valid observation.

\input{controls/classical_osd}

\paragraph{Fixed prediction/support references.} In
\cref{tab:fixed-reference}B, let $S(P,R)$ denote scoring predictions $P$ under
support $R$, with indices $0/1$ for zero/filled inputs. The prediction contrast is
$S(P_1,R_0)-S(P_0,R_0)$; the support contrast is $S(P_1,R_1)-S(P_1,R_0)$.
Their sum gives the combined change. The interaction is
$S(P_1,R_1)-S(P_0,R_1)-S(P_1,R_0)+S(P_0,R_0)$, so pathway contributions depend on the
chosen reference. The filter threshold is $0.8$. Complete scores for both filter
states appear in \cref{tab:control-factorial}A.

\subsection{Source access and spatial statistics}
The independent-source generator uses only the original $120$ ARID10 development
frames for both its bank and placement prior. Neither statistic accesses target
RGB, depth, masks or missingness. This complements the original transductive
generator, whose unlabeled evaluation frames contribute to both statistics and whose
own-shape exclusion applies only to the bank. Targets are the original $200$ ARID20/YCB10
frames and all $111$ OSD frames. An additional OSD learn45-to-test66 check is file-disjoint.

\input{controls/independent_source}

The fixed placement-attempt cap gives achieved removal of $13.91\%$ on OCID200
(range $11.25$--$16.22\%$) and $9.70\%$ on OSD111 ($8.33$--$11.13\%$) at a $20\%$
request; comparisons use these achieved doses. All $200$ packed OCID inputs match
the official dataset loader's normalized RGB, XYZ and processed labels exactly.

\paragraph{Regional missingness.} \cref{tab:control-missingness} uses per-frame
fractions within each region. Object boundaries are a 3-pixel dilated label-transition
band; observable depth edges require valid adjacent depths differing by more than
$\max(0.02\,\mathrm{m},0.02z)$. Dividing each regional rate by that frame's overall
rate before averaging gives native/added concentrations of $0.114/0.627$ on objects,
$0.561/0.582$ on boundaries and $0.341/2.012$ on observable depth edges. These are
spatial diagnostics of recorded support; the protocol does not simulate material-specific
acquisition physics.

\input{controls/regional_missingness}

The OCID200 annotation audit finds native-invalid pixels only at raw PNG label $0$.
The $188$ frames with object labels have zero native object missingness and mean added
object missingness $2.2125\%$; the $12$ frames without object labels remain in the
evaluation. These are annotation-conditional support measurements.

\subsection{Calibration and image scale}
All HouseCat6D comparisons retain $20$ fixed frames from each of five scenes.
Native and VGA resolutions are $1096\times852$ and $640\times480$; RGB uses area
resizing, depth/labels exact nearest-neighbor resizing, and intrinsics are adjusted.
Both scaling anchors were fixed in advance: the native 8-pixel gate becomes $4.59$
at VGA; the VGA 8-pixel gate becomes $13.95$ at native resolution, using the square
root of the pixel-count ratio. \cref{tab:housecat-classical} reports every local
rule and both anchors together. Scaling raises VGA Boundary-F from $18.94$ to $22.25$
versus $24.29$ for zero input. All four local rules improve both native means.
\cref{tab:housecat-scene-scales} retains every scene under both scaling anchors.

\input{controls/housecat_combined}

\input{controls/housecat_scene_scales}

\subsection{Scene sampling and timing}
The archived OCID1570 experiment contains $100$ view sequences, merged into $50$
directory-defined clusters ($26$ ARID20, $24$ YCB10). \cref{tab:control-archived-ci}
resamples whole clusters, preserving paired views, with frame-weighted estimates and
equal-cluster sensitivity. OCID200 contains $136$ ARID20 and $64$ YCB10 frames, uses
the same clusters and achieves $13.91\%$ added removal. These descriptive intervals
use $20{,}000$ paired draws without multiplicity correction; directory grouping is the
operational sampling unit. OSD file names do not establish independent scene identities.

\input{controls/clusters_combined}

For OCID200, $44/50$ clusters improve corrupted Object-F and $45/50$ improve Boundary-F.
Omitting one cluster at a time leaves gains of $1.225$--$1.565$ and $3.905$--$4.213$
points, respectively. These are post-hoc sensitivity ranges; all clusters remain in
the primary estimates. Inference-seed variation is evaluated separately.

\input{controls/timing_control}

The paired combined-minus-baseline timing difference is $-0.232$\,ms with a
descriptive 95\% interval of $[-1.738,1.044]$\,ms, retaining all $240$ trials and
resampling $20$ frames with all repeats/configurations together. The archived A800
stage sum instead changes from $84.73$ to $63.15$\,ms when replacing the measured
$28.52$\,ms filter by $6.94$\,ms filling. These are distinct implementation-specific
measurements; the four-pipeline timing does not establish a general speedup.

%% file: controls/classical_osd.tex
\begin{table}[htbp]

\centering\small

\caption{Classical controls on all 111 OSD frames; three inference seeds, original transductive bank. Standard deviations in the artifact concern inference seeds, not scene sampling.}

\label{tab:control-classical}

\begin{tabular}{lrrrr}

\toprule

Input & Clean Obj & Clean Bnd & $+20\%$ Obj & $+20\%$ Bnd \\

\midrule

Zero XYZ & 86.41 & 67.46 & 70.96 & 47.64 \\

ProxFill & 89.12 & 74.59 & 88.57 & 73.03 \\

Unconditional nearest & 88.74 & 73.58 & 87.01 & 69.26 \\

Gated nearest depth + ray & 89.20 & 74.66 & 88.68 & 73.21 \\

Telea, all holes & 88.33 & 72.34 & 86.44 & 67.29 \\

Telea, same gate & 89.07 & 73.42 & 88.95 & 72.37 \\

RGB-guided, same gate & 89.28 & 75.13 & 88.98 & 74.10 \\

\bottomrule

\end{tabular}

\end{table}

%% file: controls/independent_source.tex
\begin{table}[htbp]
\centering\small
\caption{ARID10-only bank and spatial prior; zero target-source overlap. Added removal is the achieved mean percentage of previously valid pixels.}
\label{tab:control-transfer}
\begin{tabular}{lrrrrr}
\toprule
Target / request & Added $\%$ & Input Obj & Input Bnd & Fill Obj & Fill Bnd \\
\midrule
OCID200, three seeds / 0 & 0.00 & 90.20 & 79.53 & 90.53 & 80.46 \\
OCID200, three seeds / 0.2 & 13.91 & 89.31 & 76.23 & 90.68 & 80.28 \\
OSD111, one seed / 0 & 0.00 & 86.39 & 67.41 & 88.97 & 74.47 \\
OSD111, one seed / 0.2 & 9.70 & 84.64 & 65.05 & 89.03 & 73.82 \\
\bottomrule
\end{tabular}
\end{table}

%% file: controls/regional_missingness.tex
\begin{table}[htbp]
\centering\small
\caption{OSD111 missingness rates under the original empirical corruption. Regional rates (\%); concentration is computed using each frame's own overall rate.}
\label{tab:control-missingness}
\begin{tabular}{lrrr}
\toprule
Region & Native invalid & Newly added & Total invalid \\
\midrule
Object & 2.78 & 9.56 & 12.34 \\
Background & 27.57 & 16.05 & 43.62 \\
Object boundary band & 13.69 & 8.86 & 22.55 \\
Object interior & 1.31 & 9.63 & 10.93 \\
Observable depth-edge band & 8.27 & 30.63 & 38.90 \\
\bottomrule
\end{tabular}
\end{table}

%% file: controls/housecat_combined.tex
\begin{table}[htbp]
\centering\small
\caption{HouseCat6D: the same $100$ frames at two resolutions. Object-F\,/\,Boundary-F
(\%), filter retained. The first five local rules use their declared gates; the last
two rows apply the two fixed scaling anchors. Repeated 8-pixel anchors reuse predictions.}
\label{tab:housecat-classical}
\label{tab:control-housecat}
\begin{tabular}{lcc}
\toprule
Input / scaling rule & Native $1096\times852$ & VGA $640\times480$ \\
\midrule
Zero XYZ & 41.72\,/\,21.03 & 51.16\,/\,24.29 \\
ProxFill, 8 px & 54.72\,/\,21.40 & 51.59\,/\,18.94 \\
Target-ray, same gate & 54.57\,/\,21.43 & 51.71\,/\,18.96 \\
Telea, same gate & 55.01\,/\,21.69 & 51.30\,/\,18.56 \\
RGB-guided, same gate & 55.48\,/\,22.31 & 51.19\,/\,18.97 \\
Unconditional nearest & 48.08\,/\,16.20 & 48.52\,/\,17.82 \\
Native-8 scaling & 54.72\,/\,21.40 & 55.93\,/\,22.25 \\
VGA-8 scaling & 53.34\,/\,19.05 & 51.59\,/\,18.94 \\
\bottomrule
\end{tabular}
\end{table}

%% file: controls/housecat_scene_scales.tex
\begin{table}[htbp]
\centering\small
\caption{HouseCat6D: all five scene-level Object-F / Boundary-F changes relative to
zero input (percentage points). The same frames, checkpoint and filter are used
under both scaling anchors. Duplicate 8-pixel anchors reuse the same predictions.}
\label{tab:housecat-scene-scales}
\label{tab:control-housecat-native-scenes}
\label{tab:control-housecat-vga-scenes}
\begin{tabular}{lrrr}
\toprule
Scene & Fixed 8 & Native-8 scaling & VGA-8 scaling \\
\midrule
\multicolumn{4}{l}{\emph{Native resolution}} \\
test\_scene1 & +17.98 / +1.04 & +17.98 / +1.04 & +16.79 / -1.83 \\

test\_scene2 & +9.28 / +0.37 & +9.28 / +0.37 & +6.54 / -2.59 \\

test\_scene3 & +21.36 / +1.47 & +21.36 / +1.47 & +22.57 / -0.49 \\

test\_scene4 & +11.91 / +1.46 & +11.91 / +1.46 & +12.72 / +0.93 \\

test\_scene5 & +4.47 / -2.47 & +4.47 / -2.47 & -0.55 / -5.89 \\
\midrule
\multicolumn{4}{l}{\emph{VGA resolution}} \\
test\_scene1 & +2.41 / -4.46 & +8.05 / -1.27 & +2.41 / -4.46 \\

test\_scene2 & -7.87 / -9.71 & -1.13 / -4.06 & -7.87 / -9.71 \\

test\_scene3 & +12.35 / -0.89 & +15.74 / +1.18 & +12.35 / -0.89 \\

test\_scene4 & +2.04 / -3.31 & +6.76 / +0.33 & +2.04 / -3.31 \\

test\_scene5 & -6.79 / -8.36 & -5.57 / -6.36 & -6.79 / -8.36 \\
\bottomrule
\end{tabular}
\end{table}

%% file: controls/clusters_combined.tex
\begin{table}[htbp]
\centering\small
\caption{Paired whole-cluster bootstrap: $20{,}000$ draws, paired views merged into
$50$ directory-defined clusters ($26$ ARID20, $24$ YCB10). Changes are percentage
points with descriptive 95\% intervals. OCID200 averages each frame across three
inference seeds before resampling. Achieved corruption is reported for each experiment.}
\label{tab:control-archived-ci}
\label{tab:control-subset-ci}
\begin{tabular}{llrr}
\toprule
Experiment / collection & Condition / metric & Gain (pp) & 95\% interval \\
\midrule
OCID1570, all & clean Obj & +0.317 & [0.009, 0.653] \\
OCID1570, equal-cluster & clean Obj & +0.266 & [-0.036, 0.603] \\
OCID1570, all & $+20\%$ Obj & +3.174 & [2.527, 3.872] \\
OCID1570, all & $+20\%$ Bnd & +8.876 & [7.797, 10.064] \\
OCID1570, YCB10 & clean Obj & +0.124 & [-0.305, 0.639] \\
\midrule
OCID200, all & clean Obj & +0.330 & [-0.086, 0.784] \\
OCID200, all & corrupt Obj & +1.374 & [0.703, 2.041] \\
OCID200, ARID20 & clean Obj & +0.343 & [-0.107, 0.913] \\
OCID200, ARID20 & clean Bnd & +0.794 & [0.220, 1.424] \\
OCID200, ARID20 & corrupt Obj & +1.200 & [0.416, 1.960] \\
OCID200, ARID20 & corrupt Bnd & +3.809 & [2.975, 4.643] \\
OCID200, YCB10 & clean Obj & +0.303 & [-0.572, 1.074] \\
OCID200, YCB10 & clean Bnd & +1.218 & [-0.120, 2.748] \\
OCID200, YCB10 & corrupt Obj & +1.743 & [0.463, 3.143] \\
OCID200, YCB10 & corrupt Bnd & +4.586 & [2.864, 6.410] \\
\bottomrule
\end{tabular}
\end{table}

%% file: controls/timing_control.tex
\begin{table}[htbp]
\centering\small
\caption{New server measurement of four actual pipelines: 20 fixed OSD frames, three repeats, balanced order, eight warmups and synchronization. Includes in-memory preprocessing, transfers, prediction and optional NumPy filtering; excludes file I/O, scoring and crop refinement.}
\label{tab:control-timing}
\begin{tabular}{lrrr}
\toprule
Pipeline & Fill ms & Filter ms & Total ms \\
\midrule
Zero / on & 0.00 & 7.48 & 189.77 \\
Zero / off & 0.00 & 0.06 & 182.74 \\
Fill / on & 6.56 & 6.67 & 196.51 \\
Fill / off & 6.44 & 0.06 & 189.54 \\
\bottomrule
\end{tabular}
\end{table}

%% file: sensor_evidence.tex
\FloatBarrier
\Needspace{5\baselineskip}
\section{Local support: geometric and perturbation bounds}
\label{app:conditional}

The intervention uses recorded returns after acquisition, with calibration defining
pixel coordinates or LiDAR beam directions. Sensor error and available support enter
the following conditional analysis explicitly.

\paragraph{Local geometry.} Write a donor as $X(q)=g(q)+e(q)$, where $g$ is the
underlying surface coordinate and $e$ is measurement error. If donor $q$ and target $p$
share an $L$-Lipschitz surface in the declared pixel or angular metric, the triangle
inequality gives
\begin{equation}
\|X(q)-g(p)\|_2\le\|e(q)\|_2+\|g(q)-g(p)\|_2
\le\|e(q)\|_2+Ld(p,q).
\label{eq:local-bound}
\end{equation}
Here $d$ is actual donor--target distance; the approximate-L2 implementation selects
donors but does not replace this distance in the bound. Copying improves geometric
discrepancy over an XYZ zero sentinel whenever the right-hand side is below
$\|g(p)\|_2$. The same-surface assumption and donor error determine this comparison.

\paragraph{Fixed-support stability.} Fix the valid set, fill targets and donor map,
denoting the copying operator by $T_M$. Each output retains or selects one input
entry, hence
\begin{equation}
\|T_M(X)-T_M(Y)\|_{\infty,2}\le\|X-Y\|_{\infty,2},
\qquad \|X\|_{\infty,2}=\max_p\|X(p)\|_2.
\label{eq:fixed-support-bound}
\end{equation}
This follows entry by entry: each output difference equals one input difference.
It is a maximum-pointwise bound under fixed support; repeated donors can change summed
norms, and segmentation behavior is assessed empirically below.

\paragraph{Target-ray comparison.} In a zero-skew pinhole model, propagating donor
depth $z$ onto target pixel $p$ instead of copying donor XYZ changes lateral coordinates
by $(z\Delta u/f_x,z\Delta v/f_y,0)$, where $(\Delta u,\Delta v)=p-q$.
\cref{tab:recorded-geometry} uses all OSD111 frames and the same gate, scoring only
newly removed targets with an available recorded reference. Native holes have no
reference in this comparison.

\input{controls/recorded_geometry}

\FloatBarrier
\Needspace{5\baselineskip}
\section{Cumulative missingness with perturbed observations}
\label{app:cumulative}

The frozen UCN checkpoint, original $\tau=8$ and inference seed 20260917 are used on
all $111$ OSD frames. Square dilation radii $1,2,4$ of native holes create nested
missing sets. Newly removed positive-depth points are zeroed. Each condition starts
from the original recordings and draws donors only from its retained observations;
filled values never become new donors. The final condition applies fixed independent
uniform factors in $[0.99,1.01]$ to retained depth/XYZ at the strongest mask.

\input{controls/cumulative}

The filled/filter-on Object-F range is $88.69$--$89.18$ across these conditions.
All frames remain in every mean. Same-mask noise tests fixed-support perturbations;
nested masks separately test changing support. Gains hold with filtering on or off.
The controlled perturbations are not a calibrated simulation of sunlight, rain or multipath.

\FloatBarrier
\Needspace{5\baselineskip}
\section{Real-ToF transfer: protocol and consistency}
\label{app:tof}

\paragraph{Recorded data and task.} We preselect four equally spaced frames from each
of all $13$ HomebrewedDB Kinect-v2 scenes \citep{kaskman2019homebrewed}, retaining
every frame. Inputs use the released registered $1920\times1080$ RGB-D images,
depth scale and calibration ($f_x=1062.203$, $f_y=1060.9691$, $c_x=971.3832$,
$c_y=540.0661$). This is the registered image resolution. Provider registration and
systematic correction are retained. Released visible masks define the target objects;
unannotated pixels form background and first-annotation priority resolves overlap.
The diagnostic uses the paper's Object-F/Boundary-F metrics with equal frame weights.

\paragraph{Original and calibrated gates.} The primary comparison retains $\tau=8$.
A separate gate is fixed before target scoring from focal-scale correspondence,
$\tau=8\sqrt{f_xf_y}/570.35295\simeq14.89023$ pixels. The checkpoint and inference
settings are unchanged. \cref{tab:tof} reports the original-seed means and both
filter states; four additional seeds were fixed before execution and reuse exactly
the same $52$ frames and original gate.

\input{controls/tof}

\input{controls/tof_seeds}

\paragraph{Coverage and sensitivity.} All five inference seeds improve both mean
scores. They measure clustering/inference variability of one checkpoint. All $13$
scenes remain in the main aggregate, including ambient illumination (scene 5),
projected colors/intensities (scene 10) and repainted objects (scene 11). These scenes
provide coverage of the dataset's variations, rather than a paired illumination-only
experiment. With the original gate and seed, omitting any one scene leaves positive
aggregate gains: $1.73$--$3.82$ Object-F and $0.46$--$1.87$ Boundary-F. Reversing
overlap priority gives $+3.20/+1.43$ points; one 35-pixel mask is fully covered under
the primary convention. These descriptive checks leave the primary scoring unchanged.
\cref{tab:tof-scenes} retains the complete scene-level comparison.
The object-centric task is matched to the frozen tabletop checkpoint; the earlier
SUN RGB-D full-room probe gave near-zero scores and is retained as a separate
exploratory task record.

\input{controls/tof_scenes}

\FloatBarrier
\Needspace{5\baselineskip}
\section{Calibrated outdoor LiDAR support}
\label{app:outdoor}

\paragraph{Recording and geometry.} We use Ouster's public
\href{https://data.ouster.io/sdk-samples/OS2/OS2_128_bridge_sample.zip}{OS2-128 bridge
record} and sensor metadata. The primary sample is the first $50$ complete
$128\times2048$ scans (IDs 677--726), fixed before evaluation. Positive ranges define
valid returns; SDK-calibrated directions and offsets define geometry. Nearest donors
in unit-direction distance are accepted within eight horizontal sampling steps
($1.40625^\circ$).

Per-scan seeds $20261115+i$ create nested $10/20/40\%$ holdouts of originally valid
returns. The final condition keeps the $40\%$ mask and adds uniform $\pm1\%$ range
noise with SDK millimeter quantization. Every condition starts from the original
recording; withheld values are inaccessible to donor selection and retained only as
the evaluation reference. The metric is discrepancy to recorded returns, not physical
ground truth at native holes. No range trimming is applied.

\input{controls/lidar_coverage_combined}

\paragraph{Locality and complete coverage.} Three fixed permutations use seeds
$20261116$--$20261118$ plus scan index, preserving the exact copied XYZ multiset,
multiplicities and target support. \cref{tab:lidar-locality} includes all held-out
targets, retaining unfilled zeros in every variant. Local copying has lower per-scan
mean discrepancy than zero and every permutation on all $50$ primary scans, across
all four conditions; the same holds on all $74$ complete scans. This permutation is
a mechanism control for spatial correspondence.

\input{controls/lidar_locality}

At $40\%$ removal, the primary sample has $2{,}502{,}159$ held-out targets, of which
$2{,}501{,}976$ are filled. Their filled-only mean is $0.952776$\,m; including the
$183$ unchanged zeros gives $0.955466$\,m. The $74$-scan extension reuses the first
$50$ results unchanged. The record emits $76$ scans: the two truncated endpoints
contain $1888$ and $1808$ of $2048$ columns and are excluded by completeness.
All scans belong to one approximately $7.40$-second recording.
On the primary $50$ scans at $40\%$ removal, propagating the same donor range along
the target calibrated ray gives median/mean filled-target discrepancy of
$0.0260/0.937$\,m. This control combines local support with acquisition geometry;
the main copying protocol and its scoring set are unchanged.

\paragraph{Separate consumer control.} Frozen SalsaNext
\citep{cortinhal2020salsanext} is evaluated on $50$ SemanticKITTI validation scans
\citep{behley2019semantickitti,geiger2012kitti}, preselected as
$\lfloor\operatorname{linspace}(0,4070,50)\rfloor$ from sequence 08.
The official $64\times2048$ projection, normalization and support convention are
retained, with KNN post-processing off. Local adaptation copies (range, XYZ, remission),
while its target-ray control reprojects donor range using the same angular gate.
The zero baseline is the official zero-after-normalization convention. All variants
share the same retained observed-point scoring support and pooled 19-class metric
(\cref{tab:salsa}).

\input{controls/salsa}

%% file: controls/recorded_geometry.tex
\begin{table}[htbp]
\centering\small
\caption{OSD recorded-return discrepancy on newly removed, gate-eligible targets. Mean of per-frame errors (mm), all $111$ frames; native holes have no reference and are excluded from this geometry-only comparison.}
\label{tab:recorded-geometry}
\begin{tabular}{lrr}
\toprule
Input & Axial MAE & Mean 3D discrepancy \\
\midrule
Zero XYZ & 1442.36 & 1587.63 \\
Copied donor XYZ & 11.26 & 16.86 \\
Donor depth + target ray & 11.26 & 12.44 \\
\bottomrule
\end{tabular}
\end{table}

%% file: controls/cumulative.tex
\begin{table}[htbp]
\centering\small
\caption{Cumulative missingness on OSD111 with one frozen UCN checkpoint and inference seed 20260917. Scores are Object-F\,/\,Boundary-F (\%), equally averaged over frames. Added removal is relative to initially valid pixels.}
\label{tab:cumulative}
\begin{tabular}{lccccc}
\toprule
Condition & Added \% & Zero / on & Fill / on & Zero / off & Fill / off \\
\midrule
Native & 0.00 & 86.39\,/\,67.41 & 88.97\,/\,74.47 & 81.97\,/\,57.96 & 88.96\,/\,74.43 \\
Dilation 1 & 2.24 & 83.78\,/\,65.21 & 88.78\,/\,74.04 & 79.30\,/\,54.45 & 88.74\,/\,73.93 \\
Dilation 2 & 4.49 & 82.67\,/\,63.71 & 89.11\,/\,74.52 & 79.52\,/\,55.04 & 89.06\,/\,74.41 \\
Dilation 4 & 8.93 & 77.24\,/\,56.39 & 89.18\,/\,74.79 & 77.46\,/\,52.92 & 89.08\,/\,74.70 \\
Dilation 4 + $\pm1\%$ noise & 8.93 & 75.67\,/\,54.86 & 88.69\,/\,74.22 & 75.67\,/\,50.19 & 88.60\,/\,74.11 \\
\bottomrule
\end{tabular}
\end{table}

%% file: controls/tof.tex
\begin{table}[htbp]
\centering\small
\caption{Real Kinect-v2 ToF: all $52$ preselected HomebrewedDB frames, original inference seed 20260917. Object-F\,/\,Boundary-F (\%); the same raw predictions are scored with filtering on/off. No checkpoint changes or retraining.}
\label{tab:tof}
\begin{tabular}{lcc}
\toprule
Input & Filter on & Filter off \\
\midrule
Zero XYZ & 62.75\,/\,43.27 & 63.42\,/\,43.47 \\
ProxFill, $\tau=8$ & 65.86\,/\,44.66 & 66.58\,/\,44.89 \\
Calibration control, $\tau=14.89$ & 66.91\,/\,45.54 & 67.30\,/\,45.71 \\
\bottomrule
\end{tabular}
\end{table}

%% file: controls/tof_seeds.tex
\begin{table}[htbp]
\centering\small
\caption{Inference-seed consistency on the same $52$ frames and original $\tau=8$ gate. Paired Object-F\,/\,Boundary-F gains (percentage points); these are clustering/inference repeats, not training seeds or new independent datasets.}
\label{tab:tof-seeds}
\begin{tabular}{lcc}
\toprule
Seed & Gain, filter on & Gain, filter off \\
\midrule
20260917 & +3.114\,/\,+1.385 & +3.160\,/\,+1.424 \\
20260918 & +2.999\,/\,+1.570 & +2.951\,/\,+1.598 \\
20260919 & +3.695\,/\,+1.700 & +3.916\,/\,+1.719 \\
20260920 & +3.382\,/\,+1.653 & +3.492\,/\,+2.101 \\
20260921 & +3.607\,/\,+2.561 & +4.036\,/\,+2.856 \\
\bottomrule
\end{tabular}
\end{table}

%% file: controls/tof_scenes.tex
\begin{table}[htbp]
\centering\small
\caption{All $13$ HomebrewedDB scenes, four frames each, original inference seed; Object-F\,/\,Boundary-F (\%), filtering retained. The aggregate in \cref{tab:tof} retains every scene.}
\label{tab:tof-scenes}
\begin{tabular}{lccc}
\toprule
Scene & Zero XYZ & ProxFill, 8 px & Calibration control \\
\midrule
1 & 44.68\,/\,25.75 & 64.40\,/\,38.27 & 64.70\,/\,38.25 \\
2 & 64.91\,/\,38.39 & 69.54\,/\,38.67 & 68.93\,/\,37.07 \\
3 & 70.36\,/\,43.71 & 77.26\,/\,48.40 & 78.13\,/\,47.59 \\
4 & 65.70\,/\,51.87 & 64.09\,/\,54.35 & 70.33\,/\,56.68 \\
5 & 80.18\,/\,58.98 & 74.80\,/\,54.52 & 76.44\,/\,56.92 \\
6 & 73.26\,/\,55.40 & 74.24\,/\,52.81 & 75.11\,/\,55.40 \\
7 & 70.05\,/\,43.32 & 67.84\,/\,42.54 & 65.74\,/\,42.48 \\
8 & 70.13\,/\,43.44 & 72.69\,/\,46.37 & 72.56\,/\,45.39 \\
9 & 84.78\,/\,65.98 & 87.35\,/\,69.36 & 85.94\,/\,68.12 \\
10 & 70.20\,/\,48.39 & 74.35\,/\,50.00 & 72.07\,/\,50.61 \\
11 & 47.58\,/\,38.88 & 50.59\,/\,36.13 & 53.00\,/\,42.56 \\
12 & 31.35\,/\,22.11 & 36.86\,/\,24.91 & 42.86\,/\,25.11 \\
13 & 42.53\,/\,26.32 & 42.20\,/\,24.20 & 44.03\,/\,25.88 \\
\bottomrule
\end{tabular}
\end{table}

%% file: controls/lidar_coverage_combined.tex
\begin{table}[htbp]
\centering\small
\caption{OS2-128 held-out recorded returns: pooled filled-target discrepancy (m).
The first $50$ complete scans were selected before evaluation; the full-record
extension reuses them unchanged and adds the remaining $24$. Both use the same
completeness rule and frozen protocol. Coverage exceeds $99.99\%$.}
\label{tab:lidar-primary}
\label{tab:lidar-full}
\begin{tabular}{lrrrr}
\toprule
Removal & Median & Mean & 95th percentile & RMSE \\
\midrule
\multicolumn{5}{l}{\emph{Preselected first 50 complete scans}} \\
$10\%$ & 0.0392 & 0.884 & 0.603 & 11.640 \\
$20\%$ & 0.0388 & 0.895 & 0.616 & 11.738 \\
$40\%$ & 0.0385 & 0.953 & 0.677 & 12.200 \\
$40\%$ + noise & 0.0443 & 0.971 & 0.752 & 12.201 \\
\midrule
\multicolumn{5}{l}{\emph{All 74 complete scans in the record}} \\
$10\%$ & 0.0450 & 1.212 & 0.920 & 13.490 \\
$20\%$ & 0.0445 & 1.230 & 0.928 & 13.598 \\
$40\%$ & 0.0443 & 1.309 & 1.015 & 14.102 \\
$40\%$ + noise & 0.0534 & 1.334 & 1.312 & 14.103 \\
\bottomrule
\end{tabular}
\end{table}

%% file: controls/lidar_locality.tex
\begin{table}[htbp]
\centering\small
\caption{Outdoor locality control, pooled mean discrepancy over \emph{all} withheld targets (m), including unfilled targets. Shuffling permutes the same donor XYZ multiset over the same fill locations; ranges span three fixed permutations.}
\label{tab:lidar-locality}
\begin{tabular}{llrrc}
\toprule
Scans & Removal & Zero XYZ & Local copy & Shuffled copy \\
\midrule
First 50 & $40\%$ & 10.067 & 0.955 & 16.115--16.116 \\
First 50 & $40\%$ + noise & 10.067 & 0.974 & 16.114--16.116 \\
All 74 & $40\%$ & 13.157 & 1.312 & 21.244--21.253 \\
All 74 & $40\%$ + noise & 13.157 & 1.336 & 21.244--21.252 \\
\bottomrule
\end{tabular}
\end{table}

%% file: controls/salsa.tex
\begin{table}[htbp]
\centering\small
\caption{Separate range-image adaptation with frozen SalsaNext on $50$ preselected SemanticKITTI validation scans. Official 19-class mIoU (\%) on identical retained observed-point support; KNN post-processing is disabled.}
\label{tab:salsa}
\begin{tabular}{lrrr}
\toprule
Removal & Zero & Local five-channel copy & Target-ray control \\
\midrule
Native & 57.22 & 54.47 & 52.76 \\
$10\%$ & 56.71 & 53.62 & 52.05 \\
$20\%$ & 56.56 & 52.65 & 50.96 \\
$40\%$ & 55.00 & 50.97 & 48.97 \\
$40\%$ + noise & 54.07 & 49.80 & 47.30 \\
\bottomrule
\end{tabular}
\end{table}

%% file: calibration.tex
\FloatBarrier
\Needspace{10\baselineskip}
\section{Combining sensor calibration and local input refinement}
\label{app:sensor-composition}
\label{app:calibration-seeds}

\paragraph{Common protocol.} These additional controls use the same 52 HomebrewedDB
Kinect-v2 frames from all 13 scenes, the original frozen UCN checkpoint, masks,
annotation priority and inference settings of \cref{app:tof}. We retain five inference
seeds (20260917--20260921), both validity-filter states and all frames. No training,
target-label fitting or accuracy-based parameter selection is performed. Previously
computed predictions are reused exactly where the input and seed are unchanged;
new controls are scored with the same metrics. Repeated seeds measure inference
variability, not additional independent data. Tables report equal-frame means
averaged over seeds as percentages; differences are in percentage points.

\paragraph{Calibration of neighborhood extent.} We complete the calibration-scaled
gate comparison over the same five seeds, using the already fixed rule
$\tau=8\sqrt{f_xf_y}/570.35295\simeq14.89023$ pixels. Four new calibrated runs
complement the original-seed result; the original $\tau=8$ method is unchanged.
\cref{tab:tof-calibration-repeat} reports all three inputs and both filter states.
With the original filter enabled, the calibrated gate improves Object-F and Boundary-F
over zero input in every seed, averaging $+3.90/+2.13$ points. Its added mean gain
over the original gate is $+0.54/+0.36$ points and is positive in each seed.
The corresponding descriptive 95\% scene-bootstrap intervals are
[-0.50, +1.74] and [-0.66, +1.55] points. Thus the seed consistency concerns
this fixed sample; the intervals retain uncertainty across its 13 scenes.

\input{controls/tof_calibration_repeat}

\paragraph{Sensor-specific depth correction.} HomebrewedDB reports the Kinect-v2
correction $d_c=1.0186d-13.1$ (millimeters) and states that it is applied to the
released data \citep{kaskman2019homebrewed}. We use the published coefficients
without fitting. For positive released depth $z_c$ in meters, we construct the
\emph{inverse-calibration control}
\[
z_{\mathrm{inv}}=(z_c+0.0131)/1.0186.
\]
The complete XYZ vector is scaled by $z_{\mathrm{inv}}/z_c$; zero entries, camera
rays, image registration and annotations are retained. We check the affine round
trip and unchanged fill targets and donor assignments. This isolates the recorded
depth-scale correction. It does not reconstruct raw ToF phase or amplitude, undo
registration or simulate acquisition physics. The released-depth conditions reuse
the exact original predictions, rather than numerically round-tripped inputs.

\paragraph{Factorial comparison.} \cref{tab:tof-correction-factorial} crosses the
inverse/released depth conditions with zero input/original ProxFill ($\tau=8$).
The two inverse-control inputs require 520 new forward passes across five seeds;
the other two conditions reuse the frozen results. The filter-on mean ProxFill
gain is $+3.32/+1.60$ points on the inverse control and $+3.36/+1.77$ after
the published correction (Object-F/Boundary-F). The correction contrast is
$+0.17/+0.15$ without ProxFill and $+0.20/+0.33$ with ProxFill. The full
combination differs from inverse zero input by $+3.53/+1.93$ points; the
factorial interaction is $+0.04/+0.18$ points. All four conditions are
retained, allowing the component effects to be assessed separately.

\input{controls/tof_correction_factorial}

\paragraph{Uncertainty and retained records.} For each contrast we average inference
seeds within each scene, then resample the 13 scenes with replacement (20,000 draws,
seed 20261118). The 95\% intervals for the correction contrast with ProxFill are
[-0.09, +0.50] and [-0.26, +0.94] points. The artifact retains
every per-seed and per-scene result, both filter states, all six factorial contrasts
and their intervals. Independent rescoring reproduces all 1,040 new factorial
prediction evaluations and 416 additional calibrated-gate evaluations. These controls assess
compatibility and measured component effects on this object-segmentation sample.

\paragraph{Sensor-aware composition and outlook.} A concrete extension first uses
sensor-native confidence or a calibrated depth correction to obtain accepted,
corrected observations. ProxFill then fills eligible missing entries using only
those accepted observations as donors, with a neighborhood set by camera or beam
calibration; the downstream segmentation weights remain fixed. Confidence screening
also changes the available support, so its threshold and the local gate should be
specified together. A matched four-condition comparison (input only, sensor
processing only, ProxFill only, and their combination) can separate the component
effects and their interaction. Future acquisitions can provide native confidence,
ToF amplitude or phase, and measured illumination, range and environmental conditions.
These would extend the present recorded-depth and geometric-calibration controls to
acquisition-dependent confidence and correction, with both geometric and downstream
metrics evaluated on the same scenes.

%% file: controls/tof_calibration_repeat.tex
\begin{table}[!htbp]
\centering
\small
\setlength{\tabcolsep}{5pt}
\caption{Calibration-scaled gate across all five inference seeds. Entries are equal-frame means over the same 52 HomebrewedDB frames, then averaged over seeds (\%). The first-seed results in Table~\ref{tab:tof} remain unchanged.}
\label{tab:tof-calibration-repeat}
\begin{tabular}{lrrrr}
\toprule
& \multicolumn{2}{c}{Filter on} & \multicolumn{2}{c}{Filter off} \\
Input & Object-F & Boundary-F & Object-F & Boundary-F \\
\midrule
Zero input & 62.68 & 43.19 & 63.22 & 43.21 \\
Original ProxFill, $\tau=8$ & 66.04 & 44.96 & 66.73 & 45.15 \\
Calibration-scaled gate & 66.57 & 45.32 & 66.95 & 45.46 \\
\bottomrule
\end{tabular}
\end{table}

%% file: controls/tof_correction_factorial.tex
\begin{table}[!htbp]
\centering
\small
\setlength{\tabcolsep}{5pt}
\caption{Published depth-correction control crossed with ProxFill. All 52 frames and five inference seeds are retained; entries are mean scores (\%). ``Inverse'' denotes the derived affine inverse-calibration control, not raw sensor measurements. ``Released'' retains the provider-corrected depth exactly.}
\label{tab:tof-correction-factorial}
\begin{tabular}{lrrrr}
\toprule
& \multicolumn{2}{c}{Filter on} & \multicolumn{2}{c}{Filter off} \\
Input & Object-F & Boundary-F & Object-F & Boundary-F \\
\midrule
A: Inverse, zero input & 62.51 & 43.03 & 63.02 & 43.14 \\
B: Released, zero input & 62.68 & 43.19 & 63.22 & 43.21 \\
C: Inverse + ProxFill & 65.83 & 44.63 & 66.54 & 44.81 \\
D: Released + ProxFill & 66.04 & 44.96 & 66.73 & 45.15 \\
\bottomrule
\end{tabular}
\end{table}

%% file: transfer_checks.tex
\FloatBarrier
\Needspace{10\baselineskip}
\section{Independent corruption at matched severity and transparent objects}
\label{app:matched-depth}

\paragraph{Reaching the requested removal rate.}
In \cref{tab:control-transfer}, the original placement budget often expires before
the generator removes $20\%$ of valid pixels. We repeat the test using the same
$120$ ARID10 source frames for both the component bank and the location prior.
We keep the seed $20260831+i$ for target index $i$ and raise the attempt limit
from $12K$ to $120K$ for $K$ eligible shapes. Each extended mask contains every
previously removed pixel. We stop after removing at least $\lfloor 0.2V\rfloor$
of the $V$ initially valid pixels. Pasting the final shape in full can slightly
exceed this count. All $311$ frames reach the integer target.

We use the original UCN checkpoint, $\tau=8$, one inference seed ($20260917$)
and a GeForce RTX 4060 Laptop GPU. The filter thresholds are $0.8$ on OSD and
$0.5$ on OCID. We evaluate both inputs on the same corrupted
frame. For each frame $i$, let $V_i$ be its original valid count and $R_i$ the
number of those pixels covered by the union of the new holes. The reported severity is
the mean of $R_i/V_i$ across frames. Original holes and overlapping pastes are never
counted twice. The extended test changes the number of placements but leaves the
source bank, location prior and predictor fixed.

\Needspace{22\baselineskip}
\begin{table}[H]
\centering\small
\caption{Independent ARID10 source with an extended placement budget.
Scores are equal-frame means of Object-F and Boundary-F (\%). The two filter
settings reuse each variant's raw predictions.}
\label{tab:matched-depth}
\setlength{\tabcolsep}{5pt}
\begin{tabular}{lrrlrr}
\toprule
Target & Frames & Removed & Filter & Original input & \textsc{ProxFill}\\
\midrule
OSD & 111 & $20.02\%$ & On  & 82.29\,/\,60.23 & 88.76\,/\,73.44\\
    &     &            & Off & 82.78\,/\,59.95 & 88.85\,/\,73.45\\
OCID & 200 & $20.02\%$ & On  & 88.16\,/\,73.10 & 90.55\,/\,80.15\\
     &     &            & Off & 88.08\,/\,72.97 & 90.17\,/\,79.58\\
\bottomrule
\end{tabular}
\end{table}

With filtering enabled, \textsc{ProxFill} gains $6.47/13.22$
points on OSD and $2.39/7.04$ on OCID. These contrasts compare inputs within
the same run. Hardware and seed coverage differ from \cref{tab:control-transfer},
so the change in absolute scores between tables cannot be attributed solely to severity.

\paragraph{Where transparent objects lose depth.}
We use all four Intel D435 real-validation pairs in the
\href{https://github.com/Shreeyak/cleargrasp/tree/0688647e49380139e440bacbe8562132bb2afbd7/data/sample_dataset/real-val/d435}{ClearGrasp sample}
\citep{sajjan2020cleargrasp}. Each pair compares a transparent object with an
opaque replica. Among pixels with a valid opaque reference, we measure how often
the transparent observation lacks depth. We use the ARID10 generator on the
opaque reference with each pair's observed whole-frame loss as the target.
One draw per pair uses seed $20260831$ plus the numeric frame identifier,
extending the placement budget to $1200K$ when needed. Object masks enter only
the regional analysis. We give each pair equal weight.

\begin{table}[H]
\centering\small
\caption{Missing depth relative to valid opaque-reference pixels, averaged over
four pairs. Matching the overall rate leaves a large discrepancy inside objects.}
\label{tab:transparent-depth}
\begin{tabular}{lrrr}
\toprule
Source & Whole frame & Inside object & Outside object\\
\midrule
Observed transparent image & $14.19\%$ & $49.98\%$ & $10.89\%$\\
Generated on opaque reference & $14.20\%$ & $4.34\%$ & $15.19\%$\\
\bottomrule
\end{tabular}
\end{table}

On the observed transparent-object holes with valid reference depth, the
eight-pixel gate covers $51.03\%$ of targets on average. Retaining zeros outside
the gate, mean absolute depth discrepancy falls from $0.615$ to $0.312$\,m.
Opaque replicas can differ in alignment. These four examples probe material
dependence and depth discrepancy. They provide no instance-segmentation estimate
for the full ClearGrasp dataset.